\PassOptionsToPackage{table}{xcolor}
\documentclass[10pt,twocolumn,letterpaper]{article}
\usepackage[pagenumbers]{cvpr27/cvpr}
\usepackage{colortbl}
\usepackage{float}
\usepackage{makecell}
\usepackage{multirow}
\usepackage{placeins}
\usepackage{tikz}
\usepackage{xr-hyper}
\usepackage{refcount}

\definecolor{cvprblue}{rgb}{0.21,0.49,0.74}
\usepackage[pagebackref,breaklinks,colorlinks,allcolors=cvprblue]{hyperref}

\newcommand{\ablbawidth}{70}

\usetikzlibrary{arrows.meta,fit,backgrounds,calc}

\makeatletter
\@ifpackagelater{lineno}{2026/02/11}{%
  \RemoveFromHook{build/column/before}[lineno]%
  \AddToHook{build/column/after}{%
    \setbox\@outputbox\vbox{%
      \boxmaxdepth\@maxdepth
      \protected@write\@auxout{}{%
        \string\def\string\@LN@column{\if@firstcolumn1\else2\fi}}%
      \box\@outputbox}}%
}{}
\makeatother

\AtBeginDocument{%
  \crefname{section}{Sec.}{Secs.}%
  \Crefname{section}{Section}{Sections}%
  \crefname{table}{Tab.}{Tabs.}%
  \Crefname{table}{Table}{Tables}%
}

\newcommand{\method}{CoWTracker2\xspace}

\newcommand{\davgvis}{\ensuremath{\delta_\text{avg}}\xspace}
\newcommand{\apd}{\ensuremath{\text{APD}_\text{3D}}\xspace}
\newcommand{\ua}{$\uparrow$}
\newcommand{\da}{$\downarrow$}
\newcommand{\real}{\mathbb{R}}
\newcommand{\sample}{\operatorname{sample}}

\newcolumntype{x}[1]{>{\centering\arraybackslash}p{#1pt}}
\newcommand{\tablestyle}[2]{\setlength{\tabcolsep}{#1}\renewcommand{\arraystretch}{#2}\centering\footnotesize}

\makeatletter
\renewcommand{\paragraph}{%
  \@startsection{paragraph}{4}%
  {\z@}{-0.5em}{-0.5em}%
  {\normalfont\normalsize\bfseries}%
}
\makeatother

\def\confName{CVPR}
\def\confYear{2027}

\title{\method: Motion-Aware Sparse Point Tracking by Warping}
\author{Zihang Lai$^{1,2}$ \qquad Tom Monnier$^{2}$ \qquad Andrea Vedaldi$^{1,2}$\\[0.6em]
$^{1}$Visual Geometry Group, University of Oxford \qquad $^{2}$Meta}

\begin{document}
\twocolumn[{%
\renewcommand\twocolumn[1][]{#1}%
\maketitle
\vspace{0.5em}
\begin{center}
\captionsetup{type=figure}
\includegraphics[width=\linewidth]{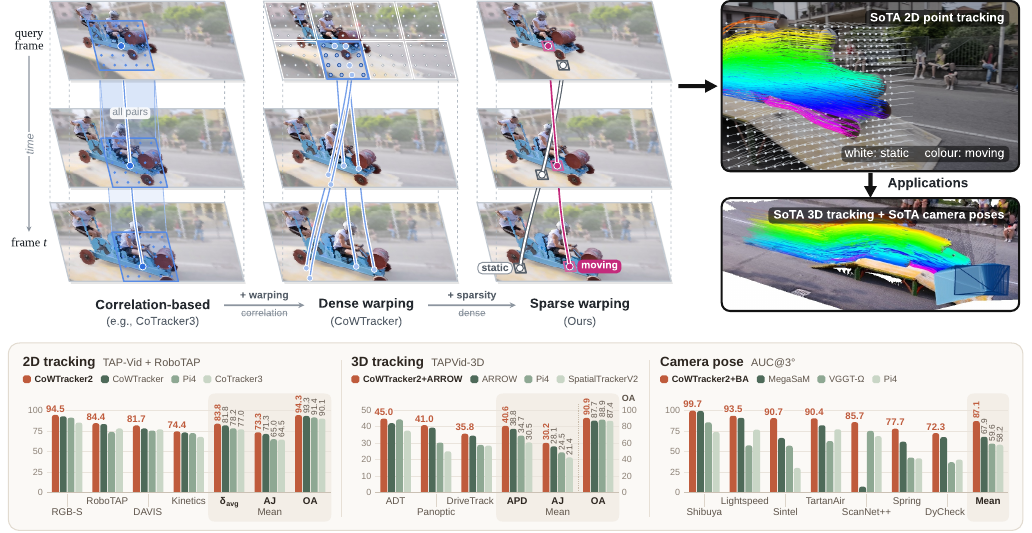}%
\captionof{figure}{
\emph{Left:}
Correlation features track only the points that are needed, using one token per track, but forget visual information.
Warped dense features preserve visual information, but track all pixels rather than the points one needs, and share one token across a patch of pixels, confounding their motion when the patch straddles object boundaries.
Our new \textbf{\method} combines the advantages of the other two and uses visual information to discriminate between apparent and actual physical motion of points.
\emph{Right:} \method achieves state-of-the-art performance in 2D tracking and in downstream applications such as 3D tracking and camera pose estimation in dynamic videos.
}%
\label{fig:teaser}
\end{center}

\vspace{1em}
}]

\begin{abstract}
Feature warping has emerged as an excellent alternative to correlation volumes for dense point tracking.
Yet many applications need tracks for only a few points, which sparse trackers provide more efficiently, flexibly and precisely.
We thus introduce \method, which ports warping to sparse tracking.
The key is to restore the local context that sparse tracking loses by co-tracking support points around the queries.
We use the fact that warping preserves raw image features to predict whether each point moves in the world with a single additional linear layer.
Fine-tuned only on synthetic data, \method outperforms the state of the art on TAP-Vid and RoboTAP, including dense trackers that process the whole image, improving over the strongest prior tracker by 2.0 AJ on average and 4.5 AJ on DAVIS\@.
The gains carry over to downstream tasks: lifted to 3D with a reconstruction network, its tracks achieve state-of-the-art results on TAPVid-3D, and, used for bundle adjustment, its tracks and motion states raise the average AUC@3 on five dynamic benchmarks from 77.2 for MegaSaM to 86.8.
Project website: \url{https://facebookresearch.github.io/cowtracker2/}.
\begin{figure*}[t]
\centering
\includegraphics[width=\linewidth]{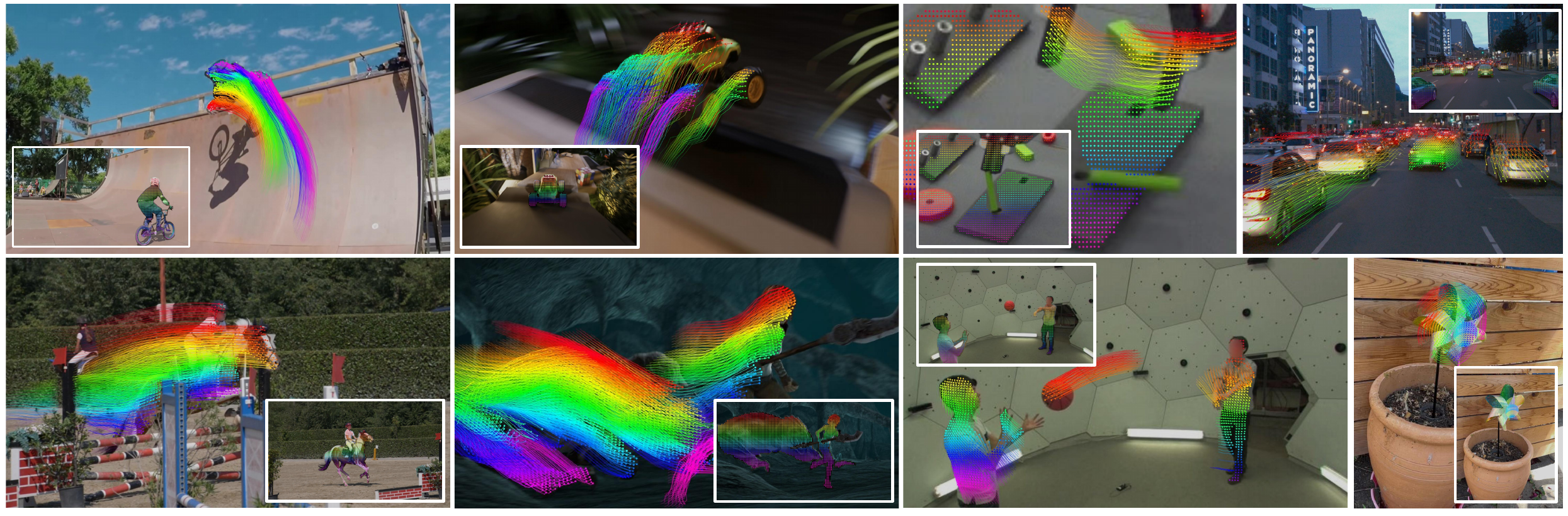}
\vspace{-2em}
\caption{\textbf{Qualitative 2D point tracking} with \method on diverse scenes; insets show the query points in the query frame.
From left to right: real videos with large deformations (DAVIS~\cite{Perazzi2016}); dark synthetic videos with fast motion (Lightspeed~\cite{rockwell25dynamic}, Sintel~\cite{butler12a-naturalistic}); and specialised settings, namely robot manipulation (RoboTAP~\cite{vecerik2024robotap}), a capture dome with unusual intrinsics (Panoptic Studio~\cite{joo15panoptic}), driving with many similar-looking vehicles (DriveTrack~\cite{balasingam24drivetrack:}) and a fast-spinning pinwheel (DyCheck~\cite{gao22monocular}).}%
\label{fig:tracks}
\vspace{-1em}
\end{figure*}

\end{abstract}

\section{Introduction}%
\label{sec:intro}

Point tracking~\cite{shi94good} is an important problem in computer vision, with applications in 3D reconstruction and robotics.
Modern work focuses on the \emph{track-any-point} (TAP) formulation~\cite{harley22particle,doersch22tap-vid:}, where a learned model tracks arbitrary points in a video.
TAP trackers differ in which points they track and in how they match them across frames.
\emph{Sparse} trackers such as PIPs~\cite{harley22particle}, TAPIR~\cite{doersch23tapir:} and CoTracker~\cite{karaev24cotracker,karaev25cotracker3} track an arbitrary set of query points, whereas \emph{dense} trackers such as DELTA~\cite{ngo24delta:}, AllTracker~\cite{harley25alltracker:} and CoWTracker~\cite{lai26cowtracker} borrow from optical flow~\cite{teed20raft:,wang25waft:} and estimate the motion of every pixel of a reference frame.
Most of these trackers match points through a \emph{correlation volume}, which scores the similarity between the feature of a point and the features of the target frame around its current estimate.
CoWTracker, one of the best TAP trackers, instead uses the \emph{warping} mechanism of WAFT~\cite{wang25waft:}: it warps the features of every target frame back to the reference frame according to the current track estimate.
So far, however, warping has only been used for dense tracking~\cite{lai26cowtracker,trackeverything26}.

Sparse tracking has three advantages over dense tracking in many cases.
First, it is \emph{light}: its computational cost grows with the number of points rather than with the image resolution, which is advantageous in applications like Structure from Motion (SfM) and visual odometry that only need hundreds of tracks.
Second, it is \emph{flexible}, because each query can be specified in a different frame, whereas the queries of a dense tracker are tied to a single reference frame.
Third, it is \emph{precise}: it tracks each query at its exact sub-pixel location, with a transformer token of its own.
A dense tracker cannot incur one token per pixel: CoWTracker, for instance, uses a single token for the motions of $8\times8=64$ pixels, which it recovers by upsampling, and must then interpolate sub-pixel queries from neighbouring tracks.

In this paper, we ask whether sparse tracking can also benefit from warping.
Compared to correlation, we expect warping to be \emph{simpler}: a correlation-based tracker compares each point with a window of target features, usually at several levels of a feature pyramid, whereas warping samples the target features at a single location per point.
Warping also \emph{preserves raw image features}: a correlation volume reduces features to similarities, whereas warping passes them to the network downstream.
The latter then learns end-to-end how to use features optimally for matching and other tasks, such as predicting the motion state, discussed below.

Since warping reduces to sampling the target features at the current estimate of each point, it applies equally well to a dense grid and to arbitrary query points.
We use this fact to build \method, a sparse tracker that retains the warp-and-refine update of CoWTracker but applies it to query points, with one token per point and frame.
Spatial attention lets every point reason about all others and temporal attention about its own trajectory~\cite{karaev24cotracker}.

The main drawback of using warping in this way is the loss of local context.
In a dense tracker, every track can draw on its neighbours, whereas a sparse tracker sees only its queries.
As suggested in~\cite{karaev24cotracker}, context is important for tracking accuracy.
We restore local context by tracking support points around the queries, and find that, with the same backbone, data and schedule, such a sparse head can be more accurate than a dense one.

\begin{figure*}[t]
\centering
\includegraphics[width=\linewidth]{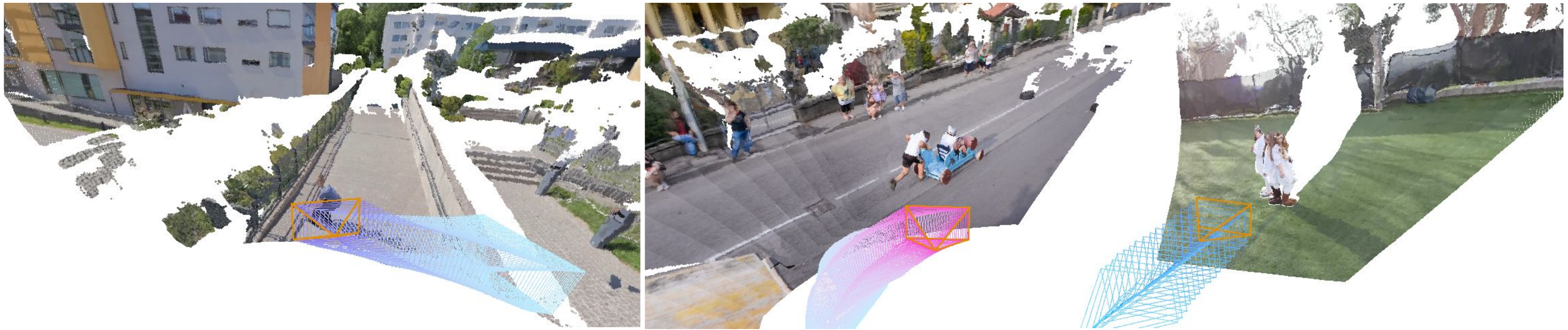}
\vspace{-2em}
\caption{\textbf{Camera estimation on dynamic videos.}
Cameras recovered by \method with bundle adjustment, drawn as frustums coloured by time; the per-frame depth maps of VGGT-$\Omega$~\cite{wang26vggt-omega} are fused into a single point cloud with these cameras.
The trajectories are accurate and smooth despite the moving people, and consistent enough to stitch the depth of all frames into a coherent scene.}%
\label{fig:camera}
\vspace{-1em}
\end{figure*}

We further enrich our tracker with the ability to predict the \emph{motion state} of each point, \ie, whether it has moved in the world since the query frame, independently of the camera motion.
Bundle adjustment requires exactly this distinction to decide which observations constrain the cameras.
Prior work obtains it from optical-flow residuals~\cite{zhang24monst3r:}, per-pixel motion maps~\cite{li25megasam:}, segmentation networks~\cite{rockwell25dynamic} or dedicated modules~\cite{chen24leap-vo:,datapsfm24}.
Because warping preserves the raw features, \method reads out the motion state from the tracker itself with a single additional linear layer, drawing on geometry-aware backbone features~\cite{wang26vggt-omega} and on the trajectories of all other tracked points (\cref{fig:teaser}).

When tracking a limited number of points, \method is faster and requires less memory than its dense counterpart, \eg, 19 instead of 47\,GB on DAVIS (\cref{fig:speed}).
Trained only on Kubric~\cite{greff22kubric:}, it achieves state-of-the-art results (\cref{fig:tracks}) on the DAVIS, Kinetics and RGB-Stacking subsets of TAP-Vid~\cite{doersch22tap-vid:} and on RoboTAP~\cite{vecerik2024robotap}, improving over CoWTracker by 2.0 AJ on average and by 4.5 AJ on DAVIS, and over the offline CoTracker3 by 10.6 AJ.
When its tracks are lifted to 3D, \method also outperforms TrackEverything~\cite{trackeverything26} and ARROW~\cite{fradlin26arrow:} on TAPVid-3D~\cite{koppula24tapvid-3d:} with the same geometry.
Used for bundle adjustment, its tracks and motion state yield more accurate cameras than prior methods (\cref{fig:camera}), raising the average AUC@3 on five dynamic benchmarks from 77.2 for MegaSaM~\cite{li25megasam:} to 86.8, and on Sintel from 66.4 to 90.7.

In summary, our contributions are:
(i) we show that sparse point trackers can benefit from warping like their dense counterparts, with gains in simplicity and accuracy;
(ii) we show that \method, although it sees only the context around its queries, outperforms a dense tracker with the same backbone and sets a new state of the art in 2D point tracking;
(iii) we add the ability to predict the motion state of points; and
(iv) we use these outputs to improve 3D point tracking and bundle adjustment.

\section{Related work}%
\label{sec:related}

\paragraph{Tracking any point.}
Learned point tracking builds on PIPs~\cite{harley22particle}, which revisits Particle Video~\cite{sand08particle}, and on the TAP-Vid benchmark~\cite{doersch22tap-vid:}.
Most trackers, such as TAPIR~\cite{doersch23tapir:}, PIPs++~\cite{zheng23pointodyssey:}, LocoTrack~\cite{cho24local} and CoTracker~\cite{karaev24cotracker,karaev25cotracker3}, refine tracks iteratively from correlation features.
BootsTAP~\cite{doersch24bootstap:} and CoTracker3~\cite{karaev25cotracker3} also train on pseudo-labelled real videos.
TAPTR~\cite{li24taptr:} casts tracking as DETR-style~\cite{carion20end-to-end} detection, and later trackers avoid explicit cost volumes but still compare features through attention weights or patch classification~\cite{li2024taptrv2,qu24taptrv3,aydemir25trackon}, or decode tracks as tokens~\cite{zholus25tapnext:}.
Dense trackers such as DOT~\cite{le-moing24dense}, DELTA~\cite{ngo24delta:}, AllTracker~\cite{harley25alltracker:} and CoWTracker~\cite{lai26cowtracker} estimate the motion of every pixel of a query frame.

\paragraph{Correlation and warping.}
Cost volumes are a staple of optical flow~\cite{dosovitskiy15flownet:,sun18pwc-net:,teed20raft:,wang2024sea} and learned object tracking~\cite{bertinetto16fully-convolutional,valmadre17end-to-end}.
WAFT~\cite{wang25waft:} replaces them with warping, \ie by sampling the features of the second frame at the current flow estimate, much as classical optical flow methods warp images~\cite{lucas81an-iterative,memin98a-multigrid,brox04high} and Spatial Transformers warp features~\cite{jaderberg15spatial}.
CoWTracker~\cite{lai26cowtracker} and TrackEverything~\cite{trackeverything26} bring warping to dense 2D and 3D tracking; \method brings it to sparse tracking.

\paragraph{3D tracking and 4D reconstruction.}
SpatialTracker~\cite{xiao24spatialtracker:,xiao25spatialtrackerv2:}, TAPIP3D~\cite{zhang25tapip3d:}, DELTA~\cite{ngo24delta:,ngo25deltav2} and SceneTracker~\cite{wang24scenetracker:} track directly in 3D with the help of depth.
Dynamic Point Maps~\cite{sucar25dynamic,sucar26v-dpm}, Any4D~\cite{karhade25any4d:}, D4RT~\cite{zhang26efficiently}, ARROW~\cite{fradlin26arrow:} and others~\cite{feng25st4rtrack:,liu26trace,track4world26} regress 4D structure with feed-forward models.
Shape of Motion~\cite{wang25shape} instead fits a 4D representation to each video, whereas \method simply lifts its 2D tracks with predicted depth.

\paragraph{Dynamic scenes.}
Estimating cameras from dynamic videos requires discarding moving content.
DROID-SLAM~\cite{teed21droid-slam:} relies on learned confidence weights, MegaSaM~\cite{li25megasam:} and AnyCam~\cite{anycam25} learn per-pixel motion or uncertainty maps, MonST3R~\cite{zhang24monst3r:} thresholds optical-flow residuals, and other methods incorporate segmentation models~\cite{rockwell25dynamic,trackingworld25}.
ParticleSfM~\cite{zhao22particlesfm}, LEAP-VO~\cite{chen24leap-vo:}, DATAP-SfM~\cite{datapsfm24} and BA-Track~\cite{chen25back} run bundle adjustment on tracks labelled as static; LEAP-VO and DATAP-SfM predict these labels with dedicated modules in their correlation-based trackers, whereas \method decodes a motion state from the geometry-aware features that warping preserves, using a single linear layer.

\section{Method}%
\label{sec:method}

\begin{figure*}[t]
\centering
\includegraphics[width=\linewidth]{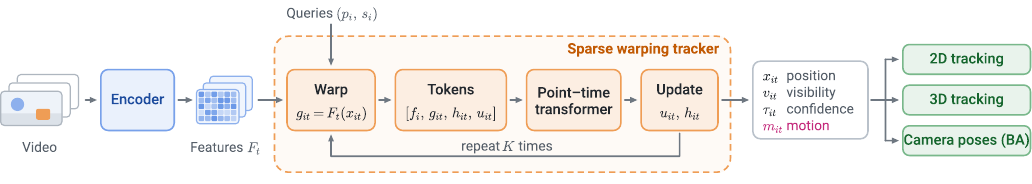}
\vspace{-2.5em}
\caption{\textbf{Overview of \method.}
For each query, the tracker iteratively warps the features of every frame at the current estimate and refines the track with a point-time transformer.
It also predicts visibility, confidence and whether each point moves in the world, and its tracks serve 2D tracking, 3D tracking and camera estimation.}%
\label{fig:method}
\vspace{-1em}
\end{figure*}

We formally define the tracking task in \cref{sec:problem}, describe our method in \cref{sec:features,sec:tracker,sec:dynamic}, and introduce its applications in \cref{sec:geometry}; the supp.~mat\@. discusses how \method relates to dense tracking.
\Cref{fig:method} gives an overview.

\subsection{Problem definition}%
\label{sec:problem}

Let $\{I_t\}_{t=0}^{T}$ be a video with frames $I_t \in \real^{3\times H\times W}$, $t \in \mathcal{T} = \{0,\dots,T\}$.
A \emph{query} is a pair $(p_i, s_i)$ of a continuous image location $p_i \in \real^2$ and a frame index $s_i \in \mathcal{T}$.
Given $N$ queries $\mathcal{Q} = \{(p_i, s_i)\}_{i=1}^{N}$, the tracker predicts the locations
$
x_{it} = p_i + u_{it} \in \real^2
$
of the corresponding physical points in all frames $t \in \mathcal{T}$, expressing them as a displacement $u_{it}$ with $u_{is_i} = 0$.
The tracker also predicts a \emph{visibility} flag $v_{it} \in [0,1]$ indicating whether the physical point is visible in a given frame, and a \emph{confidence} $\tau_{it} \in [0,1]$ that the predicted location is accurate.

While most trackers output visibility and confidence, \method also predicts the \emph{motion state} $m_{it} \in [0,1]$, defined as follows.
Let $X_{it} \in \real^3$ be the position of the physical point in a fixed world frame at time $t$.
Then $m_{it}$ is the probability that the point has since moved in the world, \ie,
\begin{equation}\label{eq:motion}
m_{it} = P\big[\|X_{it} - X_{is_i}\|_2 > \epsilon\big].
\end{equation}
The motion state is not a function of the image displacement $u_{it}$.
When the camera moves, a static point has a large displacement but $m_{it} = 0$; a point on an object that moves with the camera has a small displacement but $m_{it} = 1$.

\subsection{Feature extraction}%
\label{sec:features}

The tracker operates on feature maps at stride $\rho = 2$, computed once per video (similar to CoWTracker~\cite{lai26cowtracker}).
The features are output by a pre-trained backbone $\Psi$ that processes all frames jointly.
We use VGGT-$\Omega$~\cite{wang26vggt-omega}, a transformer with alternating frame-wise and global attention, initialised from DINOv3~\cite{simeoni26dinov3} and trained on static and dynamic videos to predict depth and cameras; we discard its prediction heads and use the tokens of four of its layers.
A DPT decoder~\cite{ranftl21vision} upsamples these tokens to the desired stride $\rho$.%
\footnote{CoWTracker found it more accurate than bilinear and LoftUp-style~\cite{huang2025loftup} upsampling.}
Following WAFT~\cite{wang25waft:}, a lightweight convolutional network additionally computes stride-$\rho$ features directly from the RGB frames $I$.
The two feature maps are concatenated and projected by a $1\times1$ convolution $\phi$, so that
$
F_t = \phi\big(\operatorname{DPT}(\Psi(I))_t \oplus \operatorname{CNN}(I_t)\big) \in \real^{C\times(H/\rho)\times(W/\rho)}.
$

\subsection{Sparse warping tracker}%
\label{sec:tracker}

The tracker maintains, for every query $i$ and frame $t$, a displacement $u^{(k)}_{it}$ and a hidden state $h^{(k)}_{it} \in \real^{D_h}$, which it updates over $K$ iterations $k = 0,\dots,K-1$.
All points start stationary, $u^{(0)}_{it} = 0$.
Features are bilinearly sampled at continuous image locations, written $F_t(x) = \sample(F_t, x/\rho)$.
The \emph{template} of a query is its feature in the query frame, $f_i = F_{s_i}(p_i)$.
The hidden state is initialised from the template and the feature at the same location in frame $t$, $h^{(0)}_{it} = \psi\big(f_i \oplus F_t(p_i)\big)$, where $\psi$ is a linear layer.

\paragraph{Warping.}
At iteration $k$, the tracker reads the feature of frame $t$ at the current estimate,
$%
g^{(k)}_{it} = F_t\big(p_i + u^{(k)}_{it}\big),
$
which brings frame $t$ into correspondence with the template if the estimate is correct.
This is the warping operation of WAFT and CoWTracker, evaluated at one location per point instead of over the whole grid.
No feature similarity is computed: the template and the warped feature are passed to the network side by side.

\begin{table*}[t]
\centering
\setlength{\tabcolsep}{4.0pt}
\footnotesize
\begin{tabular}{llccccccccccccccc}
\toprule
\multirow{2}{*}[-0.2em]{Method} & \multirow{2}{*}[-0.2em]{Train data}
& \multicolumn{3}{c}{DAVIS}
& \multicolumn{3}{c}{RGB-S}
& \multicolumn{3}{c}{RoboTAP}
& \multicolumn{3}{c}{Kinetics}
& \multicolumn{3}{c}{Mean} \\
\cmidrule(lr){3-5}
\cmidrule(lr){6-8}
\cmidrule(lr){9-11}
\cmidrule(lr){12-14}
\cmidrule(l){15-17}
& & AJ\ua & \davgvis\ua & OA\ua
& AJ\ua & \davgvis\ua & OA\ua
& AJ\ua & \davgvis\ua & OA\ua
& AJ\ua & \davgvis\ua & OA\ua
& AJ\ua & \davgvis\ua & OA\ua \\
\midrule
\multicolumn{17}{l}{\textit{Dense trackers}} \\
\midrule
DOT~\cite{le-moing24dense} & Kub
& 60.1 & 74.5 & 89.0
& 77.1 & 87.7 & 93.3
& --- & --- & ---
& 48.4 & 63.8 & 85.2
& --- & --- & --- \\
DELTA~\cite{ngo24delta:} & Kub
& 60.8 & 75.2 & 87.6
& 72.2 & 83.0 & 91.4
& 60.2 & 73.4 & 85.6
& 51.0 & 66.6 & 84.0
& 61.1 & 74.6 & 87.2 \\
$\pi^4$~\cite{wang2026pi4} & Mix
& 60.6 & 75.5 & 89.7
& 80.9 & 91.2 & 94.1
& 60.6 & 73.8 & 90.7
& 58.0 & 72.3 & 91.0
& 65.0 & 78.2 & 91.4 \\
AllTracker~\cite{harley25alltracker:} & Kub
& 61.9 & 75.4 & 87.8
& 80.7 & 90.1 & 91.7
& 70.1 & 81.5 & 92.2
& 59.3 & 71.3 & 89.3
& 68.0 & 79.6 & 90.3 \\
AllTracker~\cite{harley25alltracker:} & Kub+Mix
& 63.3 & 76.3 & 90.1
& 81.1 & 90.0 & 92.8
& 71.9 & \underline{83.4} & 92.8
& 59.1 & 72.3 & 90.3
& 68.9 & 80.5 & 91.5 \\
CoWTracker~\cite{lai26cowtracker} & Kub
& \underline{65.5} & \underline{78.0} & \underline{92.1}
& \underline{85.4} & \underline{92.8} & \underline{94.9}
& \underline{73.2} & \underline{83.4} & \underline{94.7}
& \underline{60.9} & \underline{73.1} & \underline{91.5}
& \underline{71.3} & \underline{81.8} & \underline{93.3} \\
\midrule
\multicolumn{17}{l}{\textit{Sparse trackers}} \\
\midrule
PIPs++~\cite{zheng23pointodyssey:} & PO
& --- & 73.7 & ---
& --- & 58.5 & ---
& --- & 63.0 & ---
& --- & 63.5 & ---
& --- & 64.7 & --- \\
TAPIR~\cite{doersch23tapir:} & Kub
& 56.2 & 70.0 & 86.5
& 55.5 & 69.7 & 88.0
& 59.6 & 73.4 & 87.0
& 49.6 & 64.2 & 85.0
& 55.2 & 69.3 & 86.6 \\
CoTracker~\cite{karaev24cotracker} & Kub
& 61.8 & 76.1 & 88.3
& 67.4 & 78.9 & 85.2
& 58.6 & 70.6 & 87.0
& 49.6 & 64.3 & 83.3
& 59.4 & 72.5 & 86.0 \\
TAPTR~\cite{li24taptr:} & Kub
& 63.0 & 76.1 & 91.1
& 60.8 & 76.2 & 87.0
& 60.1 & 75.3 & 86.9
& 49.0 & 64.4 & 85.2
& 58.2 & 73.0 & 87.6 \\
LocoTrack~\cite{cho24local} & Kub
& 62.9 & 75.3 & 87.2
& 69.7 & 83.2 & 89.5
& 62.3 & 76.2 & 87.1
& 52.9 & 66.8 & 85.3
& 62.0 & 75.4 & 87.3 \\
CoTracker3 (offl.)~\cite{karaev25cotracker3} & Kub
& 63.3 & 76.2 & 88.0
& 74.0 & 84.9 & 90.5
& 59.9 & 73.4 & 87.1
& 53.5 & 66.5 & 86.4
& 62.7 & 75.3 & 88.0 \\
BootsTAPIR~\cite{doersch24bootstap:} & Kub+15M
& 61.4 & 73.6 & 88.7
& 70.8 & 83.0 & 89.9
& 64.9 & 80.1 & 86.3
& 54.6 & 68.4 & 86.5
& 62.9 & 76.3 & 87.9 \\
CoTracker3 (offl.)~\cite{karaev25cotracker3} & Kub+15k
& 64.4 & 76.9 & 91.2
& 74.3 & 85.2 & 92.4
& 64.7 & 78.0 & 89.4
& 54.7 & 67.8 & 87.4
& 64.5 & 77.0 & 90.1 \\
\rowcolor[gray]{0.9}
\method & Kub
& \textbf{70.0} & \textbf{81.7} & \textbf{93.5}
& \textbf{87.7} & \textbf{94.5} & \textbf{96.1}
& \textbf{74.1} & \textbf{84.4} & \textbf{94.8}
& \textbf{61.5} & \textbf{74.4} & \textbf{92.6}
& \textbf{73.3} & \textbf{83.8} & \textbf{94.3} \\
\bottomrule
\end{tabular}
\vspace{-0.5em}
\caption{
\textbf{2D point tracking on TAP-Vid~\cite{doersch22tap-vid:} (DAVIS, RGB-Stacking, Kinetics) and RoboTAP~\cite{vecerik2024robotap}}.
We report Average Jaccard (AJ), \davgvis and Occlusion Accuracy (OA).
Best in bold, second best underlined.
Trained only on Kubric, the sparse \method obtains the best result on every dataset and metric, ahead of both dense and sparse trackers, including those trained on additional real data.
}%
\label{tab:tapvid}
\vspace{-1em}
\end{table*}

\paragraph{Point-time transformer.}
Each point-frame pair contributes one token,
$
z^{(k)}_{it} = W_\text{in}\big(f_i \oplus g^{(k)}_{it} \oplus h^{(k)}_{it} \oplus u^{(k)}_{it}\big) + e^\text{pos}(p_i) + e^\text{time}(t),
$
where $e^\text{pos}$ is a learned position embedding evaluated at the query location and $e^\text{time}$ a fixed sinusoidal embedding of the frame index.
The tokens form an $N \times (T+1)$ array that is processed, as in CoWTracker, by a ViT~\cite{dosovitskiy21an-image} adapted to video~\cite{arnab21vivit:}: spatial self-attention layers mix the $N$ tokens of each frame, and after every second spatial layer a temporal self-attention layer mixes the $T+1$ tokens of each point.
Spatial attention lets every point attend to all other points, as in the joint tracking of CoTracker~\cite{karaev24cotracker}.
A point-wise decoder fuses the outputs of four intermediate layers into an output $r^{(k)}_{it}$, from which a linear layer updates the hidden state, $h^{(k+1)}_{it} = W_h\big(r^{(k)}_{it} \oplus h^{(k)}_{it}\big)$.
A two-layer MLP $\eta$ then reads out
$
\big(\Delta u_{it},\, \ell^{v}_{it},\, \ell^{\tau}_{it}\big) = \eta\big(h^{(k+1)}_{it}\big),
$
from which
$
u^{(k+1)}_{it} = u^{(k)}_{it} + \Delta u_{it},
$
$v_{it} = \sigma(\ell^{v}_{it})$ and $\tau_{it} = \sigma(\ell^{\tau}_{it})$.
The weights are shared across iterations, and gradients are not propagated through $u^{(k)}$ from one iteration to the next.
Displacements are predicted in feature-map pixels and converted to image pixels by multiplying them by the stride $\rho$; unlike in CoWTracker's dense head, there is no learned upsampling, so the output is not tied to a grid.

\paragraph{Support points.}
Single-point tokens lack the local context that neighbouring points provide in a dense tracker.
As in CoTracker~\cite{karaev24cotracker}, we therefore also track support points around the queries at inference and discard their outputs; unlike CoTracker, which adds a grid around each query, we take them from a regular grid and keep only the nodes near a query, so that nearby queries share their support points and the number of support points grows with the area that the queries cover rather than with the number of queries.

\subsection{Dynamic point head}%
\label{sec:dynamic}

The motion state defined in \cref{eq:motion} is read out from the hidden layer of the readout MLP $\eta$, in parallel with visibility and confidence:
$
m^{(k)}_{it} = \sigma\big(w_m^\top \, \eta_1(h^{(k+1)}_{it})\big),
$
where $\eta_1$ is the first layer of $\eta$ followed by its non-linearity, and $w_m$ is the only added parameter.
Deciding whether a point moves in the world requires separating its own motion from the motion of the camera.
Without depth or camera inputs, the head can draw on two sources of information for this: the backbone features, which VGGT-$\Omega$ uses to recover the cameras, and the trajectories of all other tracked points, which spatial attention lets each point compare with its own.

To generate the training data for the dynamic point head, we obtain $X_{it}$ for every training track from the Kubric~\cite{greff22kubric:} renders: points on objects follow the per-frame object poses, and background points are unprojected with the rendered depth.
A track is labelled as moving at frame $t$ if it has moved by more than $\epsilon = 0.01$ scene units since its query frame (about half a pixel at the median depth of our training clips).

\paragraph{Training objective.}
The tracks are supervised at every iteration with a Huber loss over visible point-frame pairs and an $L_1$ loss over occluded ones, with weights that increase over the iterations; visibility, confidence and motion state are supervised with binary cross-entropy (details in the supp.~mat\@.).

\subsection{From tracks to geometry}%
\label{sec:geometry}

\begin{figure*}[t]
\centering
\includegraphics[width=\linewidth]{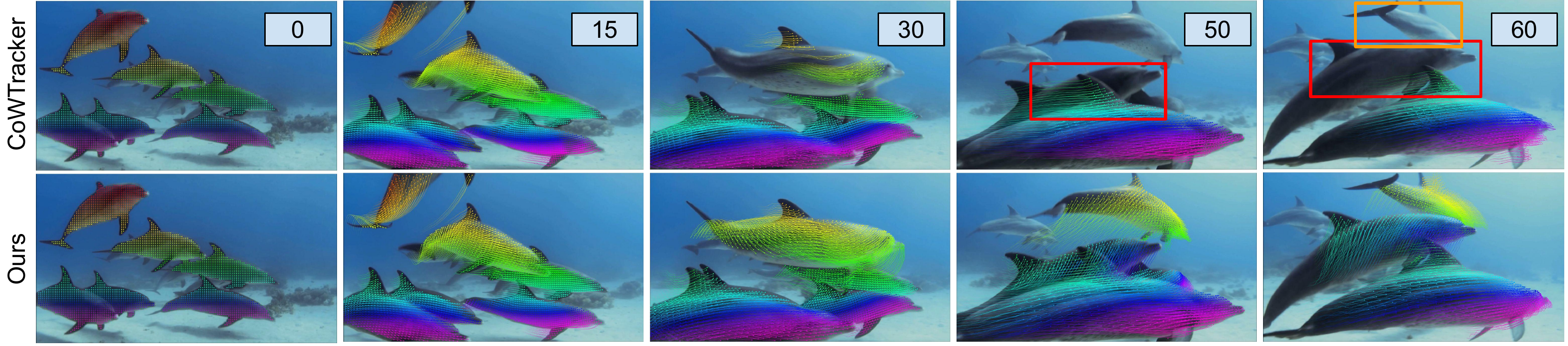}
\vspace{-2em}
\caption{\textbf{Qualitative comparison} with CoWTracker~\cite{lai26cowtracker} on a challenging underwater video, in which several dolphins of similar appearance repeatedly occlude each other; points are queried in frame~0, and frame indices are shown in the top row.
CoWTracker loses many points as the dolphins pass behind each other (boxes), whereas \method tracks them through the occlusions.}%
\label{fig:track_compare}
\vspace{-1em}
\end{figure*}

\paragraph{Dynamic bundle adjustment.}
\method provides the measurements that bundle adjustment needs from a dynamic video: long tracks, which observations are visible, and which tracks lie on static parts of the scene.
We track a regular grid of points from uniformly spaced query frames, keep their visible observations ($v_{it} > \gamma_v$), and discard the tracks whose motion state, averaged over the track, exceeds $\gamma_m$; when more than half of the tracks move, the motion state cannot single out a static background, so we keep them all.
Unlike in prior work~\cite{zhang24monst3r:,li25megasam:,rockwell25dynamic}, deciding what is static thus requires no optical flow, motion maps or segmentation network.
We initialise the cameras, intrinsics and points with a feed-forward reconstruction model~\cite{wang26vggt-omega} and refine them by minimising the robust reprojection error of the retained observations $\mathcal{O}$,
$
\sum_{(i,t)\in\mathcal{O}} \kappa\big(\|\pi(\mathbf{K}, R_t Y_i + c_t) - x_{it}\|_2\big),
$
over the camera poses $(R_t, c_t)$, the intrinsics $\mathbf{K}$ and one 3D point $Y_i$ per track, where $\pi$ is the perspective projection and $\kappa$ the Cauchy loss.
We solve this problem in two rounds, each preceded by the removal of observations whose reprojection error under the current estimate exceeds a threshold, as in COLMAP~\cite{schonberger16structure-from-motion}.
On KITTI, we run this pipeline on overlapping 125-frame segments, stitch them into a full trajectory with similarity transforms fitted on the shared frames, and close loops in a Sim(3) pose graph refined by joint non-linear optimisation.

\paragraph{3D point tracking.}
Because \method tracks points in the image, it can be combined with any source of geometry to track in 3D.
We read the depth $D_t$ predicted by a reconstruction model at each tracked location and unproject it with the camera intrinsics $\mathbf{K}$, $X^\text{cam}_{it} = D_t(x_{it})\, \mathbf{K}^{-1} [x_{it}^\top, 1]^\top$.
Keeping tracking and geometry separate lets \method benefit directly from better depth, which, given accurate 2D tracks, is the main remaining source of error (\cref{sec:exp-3d}).

\section{Experiments}%
\label{sec:experiments}

We first evaluate \method as a 2D point tracker (\cref{sec:exp-2d}) and its sub-pixel accuracy (\cref{sec:exp-subpixel}).
We then evaluate its motion state and its outputs for camera estimation by bundle adjustment (\cref{sec:exp-ba}), and for 3D point tracking (\cref{sec:exp-3d}).
\Cref{sec:ablation} ablates the design, and the supp.~mat\@. details the evaluation protocols.

\subsection{Implementation details}%
\label{sec:exp-setup}

We use VGGT-$\Omega$~\cite{wang26vggt-omega} with inputs of $384\times640$ pixels, a tracker transformer of the size of a ViT-S and $K = 6$ iterations.
We train on Kubric MOVi-F~\cite{greff22kubric:} for 50k iterations on clips of 8--15 frames and then for 10k iterations on clips of 16--120 frames.
The support points (\cref{sec:tracker}) are the nodes of a regular grid with a spacing of 4.5 pixels that lie within 28 pixels of a query.
See the supp.~mat\@. for details.

\subsection{2D point tracking}%
\label{sec:exp-2d}

\paragraph{Benchmarks.}
We evaluate on TAP-Vid~\cite{doersch22tap-vid:} DAVIS~\cite{Perazzi2016}, Kinetics~\cite{carreira2019short} and RGB-Stacking, and on RoboTAP~\cite{vecerik2024robotap}.
We report Average Jaccard (AJ), the average fraction of visible points within 1, 2, 4, 8 and 16 pixels (\davgvis), and Occlusion Accuracy (OA), following~\cite{lai26cowtracker}.

\paragraph{Results.}
\Cref{tab:tapvid} compares \method with dense and sparse trackers.
Trained only on Kubric, \method obtains the best AJ, \davgvis and OA on all four datasets, even compared with trackers fine-tuned on real videos.
On average, it improves over CoWTracker, the strongest prior method, by 2.0 AJ, 2.0 \davgvis and 1.0 OA, with the largest gain on DAVIS (+4.5 AJ, +3.7 \davgvis).
Against sparse trackers, the margin is wider: +8.8 AJ over CoTracker3 fine-tuned on 15k real videos.
The comparison with CoWTracker is the most informative, because both use the same warp-and-refine update: \method improves on all four datasets although it gives up the dense grid.
The gain does not come from the backbone (\cref{tab:abl:backbone}), and the sparse head alone outperforms the dense one with the same backbone, data and schedule (\cref{tab:abl:head}).
\Cref{fig:tracks,fig:track_compare} show qualitative results.

\begin{figure}[tb]
\centering
\includegraphics[width=\linewidth]{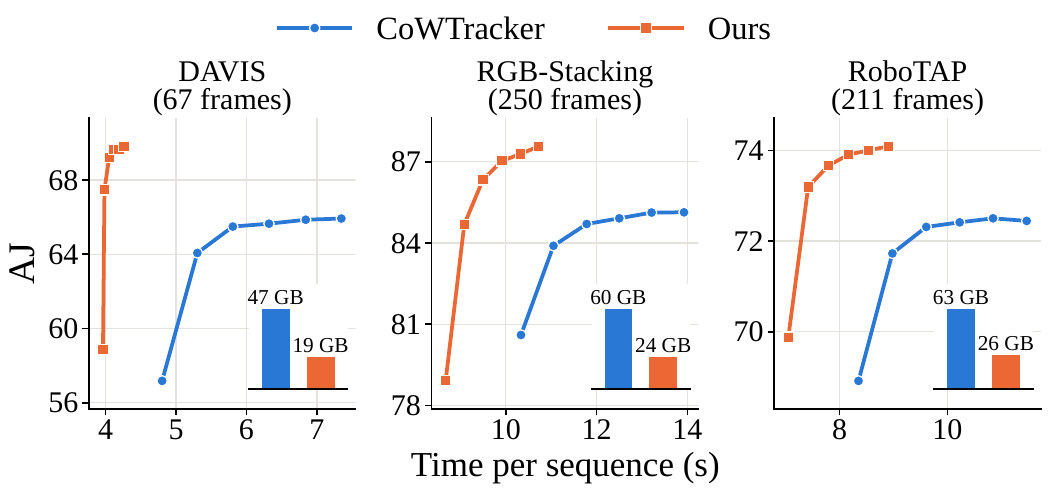}
\vspace{-2em}
\caption{\textbf{Speed--accuracy trade-off}: AJ against time per sequence for 1--6 iterations; insets: peak memory.
With three iterations, \method exceeds the best AJ of CoWTracker~\cite{lai26cowtracker}.}%
\label{fig:speed}
\vspace{-1em}
\end{figure}

\begin{table}[tb]
\tablestyle{2.5pt}{1.05}
\begin{tabular}{lcccccc}
\toprule
\multirow{2}{*}[-0.2em]{Method}
& \multicolumn{2}{c}{EPE (px)\da}
& \multicolumn{4}{c}{\% within (px)\ua} \\
\cmidrule(lr){2-3}
\cmidrule(l){4-7}
& mean & median & 0.1 & 0.25 & 0.5 & 1 \\
\midrule
CoTracker3~\cite{karaev25cotracker3} & 2.13 & 0.43 & 7.9 & 30.4 & 55.4 & 74.5 \\
CoWTracker~\cite{lai26cowtracker}, grid & 1.30 & 0.46 & 2.8 & 16.9 & 55.6 & 85.5 \\
CoWTracker~\cite{lai26cowtracker}, bilinear & 1.15 & 0.24 & 18.1 & 51.3 & 74.3 & 87.7 \\
\rowcolor[gray]{0.9}
\method & \textbf{0.87} & \textbf{0.16} & \textbf{31.8} & \textbf{65.9} & \textbf{83.5} & \textbf{92.2} \\
\bottomrule
\end{tabular}
\vspace{-0.5em}
\caption{\textbf{Sub-pixel accuracy} on 100 held-out Kubric scenes, with queries at non-integer locations.
\method, which tracks each query at its exact location, is the most precise on every metric.}%
\label{tab:subpixel}
\vspace{-1em}
\end{table}

\begin{table*}[t]
\tablestyle{2.6pt}{1.05}
\begin{tabular}{lcccccccccccccccccc}
\toprule
\multirow{2}{*}[-0.2em]{Method}
& GT
& \multicolumn{2}{c}{Sintel}
& \multicolumn{2}{c}{Spring}
& \multicolumn{2}{c}{Shibuya}
& \multicolumn{2}{c}{Lightspeed$^\dagger$}
& \multicolumn{2}{c}{DyCheck$^\ddagger$}
& \multicolumn{2}{c}{TartanAir$^\S$}
& \multicolumn{2}{c}{ScanNet++$^\P$}
& \multicolumn{3}{c}{KITTI Seq.~00$^\|$} \\
\cmidrule(lr){3-4}
\cmidrule(lr){5-6}
\cmidrule(lr){7-8}
\cmidrule(lr){9-10}
\cmidrule(lr){11-12}
\cmidrule(lr){13-14}
\cmidrule(lr){15-16}
\cmidrule(l){17-19}
& intr. & @3\ua & @30\ua & @3\ua & @30\ua & @3\ua & @30\ua
& @3\ua & @30\ua & @3\ua & @30\ua & @3\ua & @30\ua & @3\ua & @30\ua & @3\ua & @30\ua & ATE (m)\da \\
\midrule
\multicolumn{19}{l}{\textit{Feed-forward}} \\
VGGT~\cite{wang25vggt} &  & 23.9 & 65.0 & 36.5 & 73.1 & 69.8 & 95.5 & 24.8 & 73.7 & 17.0 & 71.7 & 56.8 & 93.0 & 59.0 & 93.1 & 1.3 & 25.4 & 179.46 \\
$\pi^3$~\cite{wang26pi3:} &  & 19.6 & 63.6 & 23.3 & 58.0 & 62.3 & 94.4 & 36.7 & 90.8 & 27.4 & 82.1 & 73.3 & 96.2 & 70.5 & 95.9 & 10.1 & 76.3 & 29.53 \\
DA3-Giant~\cite{lin25depth} &  & 19.7 & 65.4 & 16.1 & 57.6 & 33.0 & 89.0 & 62.0 & 94.1 & 52.7 & 90.7 & 70.1 & 93.5 & 77.9 & 97.1 & 1.4 & 17.0 & 175.32 \\
$\pi^4$~\cite{wang2026pi4} &  & 29.9 & 76.2 & 41.6 & 74.2 & 73.8 & 96.7 & 76.6 & \underline{97.4} & 40.1 & 88.7 & 77.0 & \underline{96.5} & 68.6 & 95.0 & 9.3 & 62.4 & 51.85 \\
VGGT-$\Omega$~\cite{wang26vggt-omega} &  & 57.0 & 90.7 & 42.6 & 76.2 & 85.5 & 97.8 & 57.4 & 94.2 & 36.9 & 88.2 & 62.7 & 94.9 & 75.1 & 96.5 & 11.5 & 69.4 & 43.35 \\
\midrule
\multicolumn{19}{l}{\textit{Optimisation-based (bundle adjustment or similar)}} \\
ORB-SLAM3$^*$~\cite{campos21orb-slam3:} & \checkmark & 24.4 & 39.2 & 28.8 & 34.0 & 26.8 & 33.3 & --- & --- & 30.4 & 46.5 & 12.9 & 16.2 & 0.1 & 0.3 & \underline{58.4} & \underline{95.1} & 6.77 \\
MonST3R~\cite{zhang24monst3r:} &  & 1.6 & 48.4 & 4.6 & 11.6 & 11.8 & 67.6 & 4.3 & 61.2 & 0.2 & 11.1 & 1.2 & 26.1 & 0.0 & 7.2 & \multicolumn{3}{c}{OOM} \\
DROID-SLAM~\cite{teed21droid-slam:} & \checkmark & 28.0 & 47.1 & 26.6 & 42.1 & 90.7 & 93.6 & --- & --- & 65.1 & 90.9 & \underline{88.1} & 94.2 & 8.0 & 9.9 & 17.1 & 54.6 & 117.89 \\
ParticleSfM~\cite{zhao22particlesfm} &  & 42.1 & 76.4 & 44.7 & 69.8 & 95.1 & 99.2 & 76.3 & 79.9 & 45.2 & 86.6 & 48.4 & 56.9 & 0.0 & 0.0 & \multicolumn{3}{c}{OOM} \\
LEAP-VO~\cite{chen24leap-vo:} & \checkmark & 47.8 & 81.0 & 34.1 & 67.8 & 98.3 & 99.8 & --- & --- & 36.0 & 76.0 & 49.8 & 70.9 & 1.9 & 3.4 & 23.6 & 72.4 & 43.39 \\
BA-Track~\cite{chen25back} & \checkmark & 50.4 & 88.5 & 29.1 & 64.5 & 93.8 & 97.8 & --- & --- & 28.8 & 74.1 & 37.7 & 60.8 & 1.3 & 3.8 & 24.2 & 72.1 & 48.15 \\
MegaSaM~\cite{li25megasam:} &  & 66.4 & 83.6 & 61.9 & 82.2 & \underline{99.3} & 99.6 & \underline{91.0} & 96.0 & 67.6 & 94.3 & 81.9 & 91.1 & 7.2 & 8.7 & 2.8 & 19.7 & 149.44 \\
\midrule
\rowcolor[gray]{0.9}
\method + BA &  & \textbf{90.7} & \textbf{98.6} & \underline{77.7} & \underline{90.4} & \textbf{99.7} & \textbf{100.0} & \textbf{93.5} & \textbf{99.2} & \underline{72.3} & \underline{95.2} & \textbf{90.4} & \textbf{98.4} & \underline{85.7} & \underline{97.3} & 54.2 & \underline{95.1} & \underline{4.92} \\
\rowcolor[gray]{0.9}
\method + BA & \checkmark & \underline{88.7} & \underline{97.4} & \textbf{82.9} & \textbf{95.3} & \textbf{99.7} & \underline{99.9} & --- & --- & \textbf{77.3} & \textbf{96.1} & \textbf{90.4} & \textbf{98.4} & \textbf{86.9} & \textbf{97.5} & \textbf{82.6} & \textbf{98.1} & \textbf{4.03} \\
\bottomrule
\end{tabular}
\vspace{-0.5em}
\caption{\textbf{Dynamic camera pose estimation}: pose AUC at 3\textdegree{} and 30\textdegree{} on Sintel~\cite{butler12a-naturalistic}, Spring~\cite{mehl23spring:}, TartanAir Shibuya~\cite{qiu22airdos:}, Lightspeed~\cite{rockwell25dynamic}, DyCheck~\cite{gao22monocular}, TartanAir~\cite{wang20tartanair:}, ScanNet++~\cite{yeshwanth23scannet:} and KITTI~\cite{geiger12are-we-ready} sequence~00.
Best results are in bold and second best are underlined.
$^*$ORB-SLAM3 fails to register about 39\% of the frames of the dynamic videos.
$^\dagger$No ground-truth intrinsics are provided, so methods that require them cannot be run (---).
$^\ddagger$Ground-truth poses are estimated by an SfM pipeline and may be inaccurate.
$^\S$Static scenes.
$^\P$Static scenes from the DA3 benchmark~\cite{lin25depth}, which keeps one frame in five, so the camera moves substantially between consecutive frames.
$^\|$A single long video of 4{,}541 frames, which \method processes in overlapping segments that are stitched together and refined with loop closure (\cref{sec:geometry}); OOM: out of memory.}%
\label{tab:ba}
\vspace{-1em}
\end{table*}

\paragraph{Speed-accuracy trade-off.}
\Cref{fig:speed} plots AJ against the time per sequence for \method and CoWTracker on DAVIS, RGB-Stacking and RoboTAP\@.
On all three datasets, the curve of \method lies above and to the left of that of CoWTracker: it reaches a higher AJ in less time.

\subsection{Sub-pixel accuracy}%
\label{sec:exp-subpixel}

A dense tracker estimates the motion of the pixels of a grid, so a query at a non-integer location must be read out from the tracks of neighbouring pixels, either at the nearest pixel (grid readout, as in TAP-Vid) or by bilinear interpolation; in CoWTracker, these tracks are upsampled from tokens that each stand for $8\times8$ pixels.
\method instead tracks the query at its exact location, with a token of its own.
We test whether this makes \method more precise.

\begin{table}[t]
\tablestyle{2.2pt}{1.05}
\begin{tabular}{lcccccc}
\toprule
\multirow{2}{*}[-0.2em]{Predictor}
& \multicolumn{3}{c}{Kubric (in-domain)}
& \multicolumn{3}{c}{Sintel (unseen)} \\
\cmidrule(lr){2-4}
\cmidrule(l){5-7}
& AP\ua & P@.8\ua & AUC\ua & AP\ua & P@.8\ua & AUC\ua \\
\midrule
2D displacement $\|u_{it}\|$ & 67.4 & 56.3 & 75.0 & 22.8 & 15.1 & 73.7 \\
VGGT-$\Omega$ reproj.\ residual & 86.6 & 77.9 & 88.2 & 78.3 & 58.5 & 89.2 \\
MegaSaM motion map~\cite{li25megasam:} & 66.6 & 56.9 & 75.1 & 66.0 & 61.8 & 94.3 \\
SegAnyMo tracker~\cite{huang25segmentanymotion} & 89.8 & 81.4 & 85.0 & 72.3 & 49.7 & 81.6 \\
CoTracker3 + motion head$^\dagger$ & 97.6 & 96.9 & 98.8 & 77.8 & 72.4 & 95.6 \\
\rowcolor[gray]{0.9}
\method & \textbf{99.5} & \textbf{99.7} & \textbf{99.6} & \textbf{87.5} & \textbf{86.9} & \textbf{96.1} \\
\bottomrule
\end{tabular}
\vspace{-0.5em}
\caption{\textbf{Motion state} per point and frame (\cref{eq:motion}) on held-out Kubric and Sintel: AP, precision at 80\% recall (P@.8) and ROC AUC, with moving as the positive class.
Rows 1--2 score the tracks of \method; $^\dagger$retrained on the same data.}%
\label{tab:motion}
\vspace{-1em}
\end{table}

\begin{table}[t]
\tablestyle{2.6pt}{1.05}
\begin{tabular}{llcccccc}
\toprule
\multirow{2}{*}[-0.2em]{Method} & \multirow{2}{*}[-0.2em]{Depth}
& \multicolumn{4}{c}{\apd\ua}
& \multirow{2}{*}[-0.2em]{AJ\ua} & \multirow{2}{*}[-0.2em]{OA\ua} \\
\cmidrule(lr){3-6}
& & ADT & DT & PS & Avg. & & \\
\midrule
Any4D~\cite{karhade25any4d:} & own & 6.0 & 7.1 & 3.0 & 5.4 & 3.4 & 86.1 \\
Any4D~\cite{karhade25any4d:} & VGGT-$\Omega$ & 6.8 & 7.7 & 4.5 & 6.3 & 3.6 & 84.0 \\
V-DPM~\cite{sucar26v-dpm} & own & 4.8 & 14.7 & 13.1 & 10.9 & 7.2 & 84.6 \\
SpatialTrackerV2~\cite{xiao25spatialtrackerv2:} & own & 37.7 & 28.6 & 25.1 & 30.5 & 21.4 & 87.4 \\
SpatialTrackerV2~\cite{xiao25spatialtrackerv2:} & VGGT-$\Omega$ & 43.8 & 29.4 & 24.9 & 32.7 & 23.3 & 87.2 \\
CoTracker3~\cite{karaev25cotracker3} & VGGT-$\Omega$ & 43.1 & 29.7 & 29.6 & 34.1 & 23.9 & 87.4 \\
TAPIP3D~\cite{zhang25tapip3d:} & VGGT-$\Omega$ & 45.6 & 26.7 & 30.0 & 34.1 & 24.2 & 87.1 \\
DELTAv2~\cite{ngo25deltav2} & VGGT-$\Omega$ & 44.3 & 28.4 & 30.4 & 34.4 & 24.2 & 85.7 \\
$\pi^4$~\cite{wang2026pi4} & own & 44.5 & 29.0 & 30.4 & 34.7 & 24.5 & 88.9 \\
TrackEverything~\cite{trackeverything26} & VGGT-$\Omega$ & 45.7 & 28.2 & 30.1 & 34.7 & 24.9 & 87.5 \\
\rowcolor[gray]{0.9}
\method & VGGT-$\Omega$ & \textbf{45.8} & 33.9 & 33.2 & 37.7 & 27.7 & \textbf{90.9} \\
\midrule
ARROW~\cite{fradlin26arrow:} & ARROW & 42.2 & 34.6 & 39.5 & 38.8 & 28.1 & 87.7 \\
\rowcolor[gray]{0.9}
\method & ARROW & 45.0 & \textbf{35.8} & \textbf{41.0} & \textbf{40.6} & \textbf{30.2} & \textbf{90.9} \\
\midrule
\textcolor{gray}{D4RT~\cite{zhang26efficiently}} & \textcolor{gray}{own} & \textcolor{gray}{40.8} & \textcolor{gray}{41.0} & \textcolor{gray}{49.6} & \textcolor{gray}{43.8} & \textcolor{gray}{32.8} & \textcolor{gray}{89.9} \\
\textcolor{gray}{\method} & \textcolor{gray}{GT} & \textcolor{gray}{83.3} & \textcolor{gray}{82.0} & \textcolor{gray}{77.3} & \textcolor{gray}{80.9} & \textcolor{gray}{67.3} & \textcolor{gray}{90.9} \\
\bottomrule
\end{tabular}
\vspace{-0.5em}
\caption{\textbf{3D point tracking on TAPVid-3D~\cite{koppula24tapvid-3d:}}: minival split, first 48 frames of ADT, DriveTrack (DT) and Panoptic Studio (PS), following the protocol of~\cite{trackeverything26,fradlin26arrow:,zhang26efficiently}; sorted by average \apd.
``Depth'': geometry used to obtain 3D points (own, VGGT-$\Omega$ or ARROW)\@.
Rows with the same geometry differ only in tracking: \method beats the best baseline by 3.0 \apd with VGGT-$\Omega$ geometry, and ARROW itself by 1.8 \apd, 2.1 AJ and 3.2 OA with ARROW's.
Grey, not ranked: \method with ground-truth depth, and D4RT, whose model is not released and whose baseline numbers we could not reproduce under this protocol (ours are lower, \eg for CoTracker3 with VGGT geometry).}%
\label{tab:tapvid3d}
\vspace{-1em}
\end{table}

\providecommand{\ablbawidth}{64}
\begin{table*}[t]
\centering
\subfloat[\textbf{Backbone.} VGGT is as accurate as \mbox{VGGT-$\Omega$}; the smaller V-JEPA~2.1 also works.\label{tab:abl:backbone}]{%
\tablestyle{2pt}{1.05}%
\begin{tabular}{x{56}x{28}x{28}x{28}}
\toprule
Backbone & DAVIS\ua & RGB\ua & Rob.\ua \\
\midrule
VGGT~\cite{wang25vggt} & 80.9 & 92.6 & 83.6 \\
V-JEPA 2.1~\cite{mur2026v} & 79.8 & 87.7 & 75.9 \\
\rowcolor[gray]{0.9}
VGGT-$\Omega$~\cite{wang26vggt-omega} & 80.8 & 93.1 & 83.6 \\
\bottomrule
\end{tabular}}%
\hfill
\subfloat[\textbf{Head and matching.} Sparse warping beats the dense head~\cite{lai26cowtracker} and the correlation head~\cite{karaev25cotracker3}.\label{tab:abl:head}]{%
\tablestyle{2pt}{1.05}%
\begin{tabular}{x{26}x{40}x{28}x{28}x{28}}
\toprule
Head & Matching & DAVIS\ua & RGB\ua & Rob.\ua \\
\midrule
Dense & Warping & 79.0 & 92.3 & 82.8 \\
Sparse & Correlation & 78.0 & 88.5 & 82.5 \\
\rowcolor[gray]{0.9}
Sparse & Warping & 80.8 & 93.1 & 83.6 \\
\bottomrule
\end{tabular}}%
\hfill
\subfloat[\textbf{Tracks for BA} (same BA): mean AUC on the dynamic datasets of \cref{tab:ba}.\label{tab:abl:ba}]{%
\tablestyle{2pt}{0.98}%
\setlength{\aboverulesep}{0.1ex}\setlength{\belowrulesep}{0.25ex}%
\begin{tabular}{x{\ablbawidth}x{22}x{22}x{22}}
\toprule
Method & Tracks & @3\ua & @30\ua \\
\midrule
CoTracker3 + BA & all & 72.3 & 90.5 \\
CoWTracker + BA & all & 75.9 & 90.5 \\
\method + BA & all & 77.6 & 91.7 \\
\rowcolor[gray]{0.9}
\method + BA & static & 86.8 & 96.7 \\
\bottomrule
\end{tabular}}

\vspace{-0.5em}
\caption{\textbf{Ablations.}
(a, b) \davgvis on TAP-Vid DAVIS, RGB-Stacking and RoboTAP\@; (c) pose AUC\@.
The default setting is shaded.}%
\label{tab:ablations}
\vspace{-1em}
\end{table*}

\paragraph{Results.}
\Cref{tab:subpixel} shows that \method is more precise than CoWTracker with either readout.
Its median error is 0.16 pixels, against 0.24 with bilinear interpolation and 0.46 with the grid readout.
In addition, 83.5\% of its points are within half a pixel, 9.2 points more than with bilinear interpolation and 27.9 more than with the grid readout.

\subsection{Motion state and bundle adjustment}%
\label{sec:exp-ba}

\paragraph{Motion state.}
\Cref{tab:motion} evaluates the motion state directly on held-out Kubric and Sintel, against geometric and learned alternatives and against image displacement, which ignores camera motion.
On Sintel, it reaches 87.5 AP and 86.9 precision at 80\% recall, against at most 78.3 and 72.4 for the baselines, including the same head on CoTracker3~\cite{karaev25cotracker3}.

\begin{figure}[t]
\centering
\includegraphics[width=\linewidth]{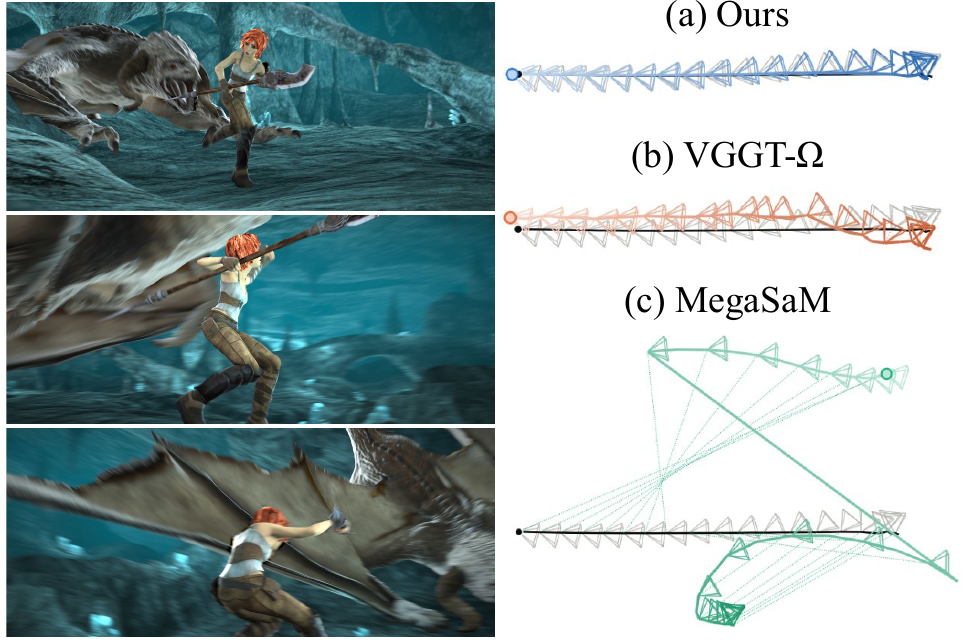}
\vspace{-2em}
\caption{\textbf{Camera trajectories on Sintel}~\cite{butler12a-naturalistic}, with the ground truth in grey.
(a) \method closely follows the ground truth; (b) the feed-forward VGGT-$\Omega$~\cite{wang26vggt-omega} recovers the overall motion but is less precise; and (c) MegaSaM~\cite{li25megasam:} fails under the large motion of this scene.
Left: frames in the sequence, brightened for visibility.}%
\label{fig:camera_compare}
\vspace{-1em}
\end{figure}

\paragraph{Camera poses.}
Bundle adjustment needs long, accurate tracks on static points, so it tests the tracks and the motion state together: \cref{tab:ba} compares the cameras that \method recovers with those of feed-forward and optimisation-based methods, and \cref{tab:abl:ba} separates the two by running the same bundle adjustment on the tracks of other trackers.
Without ground-truth intrinsics, \method outperforms every baseline on all five dynamic datasets and on both static ones, in both AUC@3 and AUC@30, including the optimisation-based methods that use ground-truth intrinsics.
Averaged over the five dynamic datasets, it raises the AUC@3 from 77.2 for MegaSaM, the strongest baseline, to 86.8.
The largest gains are on Sintel (+24.3, \cref{fig:camera_compare}) and Spring (+15.8).
Compared with VGGT-$\Omega$, the state-of-the-art feed-forward model, \method improves the average AUC@3 from 55.9 to 86.8.
On ScanNet++, every optimisation-based baseline fails, with an AUC@3 of at most 8.0: these methods optimise over consecutive frames, for example through optical flow, and break down under the large motion between them.
\method is the only optimisation-based method that still works (85.7 AUC@3), and it is also ahead of the best feed-forward model (DA3, 77.9).
On the 4{,}541-frame KITTI sequence, its trajectory error is 4.03\,m with ground-truth intrinsics and 4.92\,m without, both lower than that of ORB-SLAM3 with ground-truth intrinsics (6.77\,m), whereas the feed-forward models drift by 30 to 180\,m.
With ground-truth intrinsics, its AUC@3 is the highest (82.6), but without them it is lower than that of ORB-SLAM3 (54.2 against 58.4).
\Cref{fig:camera} shows the cameras that \method recovers on further dynamic videos.

\subsection{3D point tracking}%
\label{sec:exp-3d}

\paragraph{Results.}
\method achieves the best average \apd, AJ and OA among all ranked methods in \cref{tab:tapvid3d}.
The controlled comparisons are the most telling.
With the same VGGT-$\Omega$ geometry as the baselines, \method improves over the strongest of them, TrackEverything, by 3.0 \apd, 2.8 AJ and 3.4 OA, and over CoTracker3 lifted with the same geometry by 3.6 \apd.
The gains over the best baseline on each source are largest on DriveTrack (+4.2 \apd) and Panoptic Studio (+2.8), which contain fast-moving vehicles and deforming people, respectively.
With ARROW's geometry, \method improves over ARROW itself by 1.8 \apd, 2.1 AJ and 3.2 OA\@: given the same geometry, its tracks are more accurate than those of the model that produced it.
Because \method keeps tracking and geometry separate, it also benefits directly from better geometry: replacing VGGT-$\Omega$ with ARROW raises its average \apd from 37.7 to 40.6.
Its occlusion accuracy of 90.9 is the highest in the table and does not depend on the geometry, since it comes from the 2D visibility alone.
Finally, lifting the same tracks with ground-truth depth gives 80.9 \apd; the tracks are identical in both cases, so the gap is due to depth, and better depth estimators can translate directly into better 3D tracking with \method.

\subsection{Ablations}%
\label{sec:ablation}

\paragraph{Backbone.}
With VGGT~\cite{wang25vggt}, the backbone of CoWTracker, \method is as accurate as with VGGT-$\Omega$ (\cref{tab:abl:backbone}), so its gains over CoWTracker do not come from a stronger backbone.
\method also works with the much smaller V-JEPA~2.1~\cite{mur2026v} ViT-L (about 300M parameters).

\paragraph{Head and matching.}
With the same backbone, data and schedule, the sparse warping head of \method is more accurate than both the dense head of CoWTracker and the correlation head of CoTracker3~\cite{karaev25cotracker3} on all three datasets (\cref{tab:abl:head}), by 1.1 and 2.8 \davgvis on average, respectively.
We believe that the sparse head benefits from giving each track a token of its own, whereas the dense head shares each token among $8\times8$ pixels and recovers their tracks by upsampling, and that warping benefits from passing the raw features to the network instead of only their similarities.

\paragraph{Tracks for BA.}
With the same initialisation and optimisation (\cref{tab:abl:ba}), the tracks of \method give a mean AUC@3 of 77.6, against 72.3 for CoTracker3 and 75.9 for CoWTracker, and keeping only the tracks that its motion state marks as static raises it to 86.8.
Both its tracks and its motion state thus improve the cameras, and together they give the most accurate poses in \cref{tab:ba}.

\section{Conclusions}%
\label{sec:conclusions}

We presented \method, a point tracker that applies warp-and-refine updates to arbitrary sparse points.
Although it sees only around its queries, it is more accurate and more precise than its dense counterpart, which processes the whole image, and sets a new state of the art on TAP-Vid and RoboTAP\@.
Because warping preserves the raw features, a single linear layer also predicts which points move in the world, so that its tracks yield much more accurate cameras of dynamic videos by bundle adjustment and, lifted with depth, state-of-the-art 3D tracks.
Fine-tuning on real videos with pseudo-labels, as in CoTracker3~\cite{karaev25cotracker3}, could further improve results on deforming objects, which Kubric lacks.
For details on ethics, data protection, and copyright, please see {\small\url{https://www.robots.ox.ac.uk/~vedaldi/research/union/ethics.html}}.

{
    \small
    \bibliographystyle{cvpr27/ieeenat_fullname}
    \bibliography{vedaldi,main,references}
}

\clearpage
\setcounter{page}{1}
\maketitlesupplementary
\appendix

This supplementary material gives the implementation details (\cref{sec:supp-impl}) and evaluation protocols (\cref{sec:supp-protocols}), evaluates \method on additional benchmarks (\cref{sec:supp-bench}), relates it to dense tracking (\cref{sec:vs-dense}), analyses its support points (\cref{sec:supp-support}) and computational cost (\cref{sec:cost}), shows qualitative results (\cref{sec:supp-qual}) and discusses limitations (\cref{sec:limits}).

\section{Implementation details}%
\label{sec:supp-impl}

\paragraph{Architecture.}
We use VGGT-$\Omega$~\cite{wang26vggt-omega} at $384\times640$ pixels, \ie $24\times40$ patch tokens per frame, and feed the DPT decoder with the tokens of blocks 5, 12, 18 and 24 of its 24 blocks.
Its DINOv3 ViT-L/16 image encoder~\cite{simeoni26dinov3} is frozen, and its alternating-attention layers are fine-tuned with the tracker.
The DPT decoder and the encoder--decoder of WAFT~\cite{wang25waft:} each produce 128 channels at stride $\rho = 2$, and a $1\times1$ convolution projects their concatenation to $C = 64$ channels.
The tracker transformer consists of the 12 spatial blocks of a ViT-S (width 384, 6 heads), every second one followed by a temporal block; the point-wise decoder fuses blocks 3, 6, 9 and 12, the hidden state has $D_h = 64$ channels, the readout MLP $\eta$ has a hidden layer of 128 units, and we run $K = 6$ iterations.

\paragraph{Training.}
We train on Kubric MOVi-F~\cite{greff22kubric:} (120 frames of $512\times512$ pixels), first for 50k iterations on clips of 8--15 frames and then for 10k iterations on clips of 16--120 frames, which cover the 125-frame windows used at inference.
Clips are sampled with a random temporal stride, augmented as in CoTracker3~\cite{karaev25cotracker3} and played backwards with probability 0.5; we sample 3{,}840 queries in the first frame of each clip and use no support points during training.
We use AdamW with a learning rate and a weight decay of $5\cdot10^{-4}$ on 32 H100 GPUs, with a one-cycle schedule in the second stage, and evaluate an exponential moving average of the weights.
The motion layer is trained jointly from the start; its gradient into the shared layers is scaled by 0.1, so that it does not disturb tracking.

\paragraph{Training objective.}%
\label{sec:training}
The track loss is
\[
\mathcal{L}_\text{track} = \frac{1}{K}\sum_{k=1}^{K} \gamma^{K-k}\big(\lambda_\text{vis}\,\mathcal{L}^{(k)}_\text{vis} + \lambda_\text{occ}\,\mathcal{L}^{(k)}_\text{occ}\big),
\]
where $\mathcal{L}^{(k)}_\text{vis}$ is a Huber loss ($\delta = 6$ pixels) on the positions of the visible points after $k$ iterations, $\mathcal{L}^{(k)}_\text{occ}$ an $L_1$ loss on the occluded ones, $\gamma = 0.8$, $\lambda_\text{vis} = 0.05$ and $\lambda_\text{occ} = 0.01$.
Visibility, confidence (whether the error is below 12 pixels) and the motion state are supervised with binary cross-entropy at every iteration, and the total loss is the sum of the four terms.

\paragraph{Inference.}
The backbone and the features $F$ are computed once per query frame and shared by all the points tracked from it and by all iterations.
Sparse queries, such as those of TAP-Vid, are tracked together with support points: the nodes of a fixed grid with a spacing of 4.5 pixels that lie within 28 pixels of a query along both axes, each used only once, even when it is near several queries.
A dense set of points, such as the grids that we track for bundle adjustment, already provides its own context and needs no support points.
Videos longer than 125 frames are processed in windows of 125 frames, each preceded by the query frame and seven memory frames, as in CoWTracker~\cite{lai26cowtracker}.
A point is predicted visible if $v_{it} \ge 0.6$.

\section{Evaluation protocols}%
\label{sec:supp-protocols}

\paragraph{2D point tracking.}
We follow the query-first protocol on TAP-Vid DAVIS, RGB-Stacking and Kinetics~\cite{doersch22tap-vid:} and on RoboTAP~\cite{vecerik2024robotap}, with the evaluation code of AllTracker~\cite{harley25alltracker:}.
Frames are resized to $384\times640$ pixels, queries are passed to the model as pixel-centre coordinates, and AJ, \davgvis and OA are computed at $256\times256$ pixels.
\paragraph{Sub-pixel accuracy.}
We use 100 held-out scenes of Kubric, with their first 48 frames cropped to the aspect ratio of the model inputs.
In each scene, we query 256 points in the first frame at their exact ground-truth locations, which generally fall between pixel centres, and measure the end-point error in pixels of the original frames over about one million visible point-frame pairs.
We compare \method with the released offline CoTracker3~\cite{karaev25cotracker3} and with CoWTracker~\cite{lai26cowtracker}, whose dense field we read either at the pixel nearest to the query (grid readout, as in TAP-Vid) or by bilinear interpolation at the query location.

\paragraph{Motion state.}
On Kubric, we use 50 held-out sequences and query 3{,}840 points in the first frame; a point-frame pair is labelled as moving if the 3D point has moved by more than $\epsilon = 0.01$ scene units since the query frame, as in training.
On Sintel~\cite{butler12a-naturalistic}, we use the 14 sequences of the camera-pose evaluation, query a grid with a spacing of 10 pixels in every tenth frame, and obtain ground-truth tracks by chaining the ground-truth optical flow up to the first occlusion; we lift them to 3D with the ground-truth depth and cameras to obtain the motion labels.
The image displacement $\|u_{it}\|$ ignores camera motion, and the reprojection residual assumes that the point is static: it unprojects $x_{is_i}$ with the depth and camera that VGGT-$\Omega$ predicts for the query frame, projects it into frame $t$ with the camera predicted there and measures its distance to $x_{it}$; both are computed on the tracks of \method.
MegaSaM~\cite{li25megasam:} scores each pair with one minus the probability that the pixel is static, interpolated at the position of the point.
SegAnyMo~\cite{huang25segmentanymotion} labels whole tracks, so we run its tracker and score each track as a whole.
For CoTracker3, we add the same linear motion layer to the released offline model and retrain it on our Kubric training data and labels.
We report AP, the precision at 80\% recall and ROC AUC, with moving pairs as positives.

\paragraph{Bundle adjustment.}
We evaluate on five dynamic datasets: Sintel (the 14 sequences of the evaluation of MonST3R~\cite{zhang24monst3r:}), Spring~\cite{mehl23spring:} (24 sequences with camera translation), Lightspeed~\cite{rockwell25dynamic} (11 clips), TartanAir Shibuya~\cite{qiu22airdos:} (the 7 sequences of LEAP-VO~\cite{chen24leap-vo:}) and DyCheck~\cite{gao22monocular} (12 iPhone sequences, with COLMAP poses as ground truth); on two static datasets, TartanAir~\cite{wang20tartanair:} (36 trajectories) and ScanNet++~\cite{yeshwanth23scannet:} (the 20 scenes of the DA3 benchmark~\cite{lin25depth}); and on KITTI~\cite{geiger12are-we-ready} sequence~00 (4{,}541 frames).
We track a grid of points from uniformly spaced query frames, forward and backward in time and without support points, keep their visible observations and discard the tracks that the motion state marks as moving (\cref{sec:geometry}); the cameras, the intrinsics and one 3D point per track are initialised with VGGT-$\Omega$ and refined by robust bundle adjustment.
On KITTI, we run this pipeline on overlapping segments of 125 frames, chain them with similarity transforms and close loops in a Sim(3) pose graph, followed by a joint refinement.
Following VGGT-$\Omega$, we report the pose AUC at 3\textdegree{} and 30\textdegree{} over all pairs of frames, taking for each pair the larger of the relative rotation error and the angle between the relative translation directions, and, on KITTI, the absolute trajectory error after Sim(3) alignment.
The baselines are run with their official code.

\paragraph{3D point tracking.}
Following TrackEverything~\cite{trackeverything26}, ARROW~\cite{fradlin26arrow:} and D4RT~\cite{zhang26efficiently}, we evaluate on the first 48 frames of the TAPVid-3D~\cite{koppula24tapvid-3d:} minival split: 50 clips from each of Aria Digital Twin~\cite{pan23aria}, DriveTrack~\cite{balasingam24drivetrack:} and Panoptic Studio~\cite{joo15panoptic}.
The 2D tracks are lifted with the ground-truth intrinsics and the depth of VGGT-$\Omega$, of ARROW or of the ground truth at the tracked points, and rescaled per clip as in the official evaluation.
\apd averages the fraction of visible points within depth-scaled thresholds of 1 to 16 pixels, AJ is the 3D Jaccard index, and OA the accuracy of the predicted visibility.
The numbers of the baselines with VGGT-$\Omega$ or their own geometry are those reported by TrackEverything.

\section{Additional benchmarks}%
\label{sec:supp-bench}

\begin{table}[t]
\tablestyle{1.6pt}{1.05}
\begin{tabular}{llcccccccc}
\toprule
Method & Data & Dav. & Dri. & Ego. & Hor. & Kin. & Rgb. & Rob. & Avg. \\
\midrule
\multicolumn{10}{l}{\textit{Optical flow models}$^*$} \\
\midrule
AccFlow~\cite{wu2023accflow} & Flow & 23.5 & 26.4 & 4.0 & 12.1 & 38.8 & 63.2 & 57.9 & 32.3 \\
RAFT~\cite{teed20raft:} & Flow & 48.5 & 44.8 & 41.0 & 27.8 & 64.3 & 82.8 & 72.2 & 54.5 \\
SEA-RAFT~\cite{wang2024sea} & Flow & 48.7 & 49.4 & 44.0 & 33.1 & 64.3 & 85.7 & 67.6 & 56.1 \\
\midrule
\multicolumn{10}{l}{\textit{Dense trackers}} \\
\midrule
DELTA~\cite{ngo24delta:} & Kub & 75.3 & 67.8 & 40.3 & 41.8 & 66.5 & 83.0 & 74.8 & 64.2 \\
AllTracker-Kub~\cite{harley25alltracker:} & Kub & 75.2 & 66.1 & 60.3 & 49.0 & 71.3 & 90.1 & 82.2 & 70.6 \\
AllTracker~\cite{harley25alltracker:} & Kub+ & 76.3 & 65.8 & 62.5 & 49.0 & 72.3 & 90.0 & 83.4 & 71.3 \\
CoWTracker~\cite{lai26cowtracker} & Kub & 78.0 & 70.7 & 64.4 & 52.7 & 73.1 & 92.8 & 83.4 & 73.6 \\
\midrule
\multicolumn{10}{l}{\textit{Sparse trackers}} \\
\midrule
PIPs++~\cite{harley22particle} & PO & 62.5 & 51.3 & 38.5 & 21.4 & 64.2 & 70.4 & 73.4 & 54.5 \\
CoTracker2~\cite{karaev24cotracker} & Kub & 70.9 & 67.8 & 43.2 & 33.9 & 65.8 & 73.4 & 73.0 & 61.1 \\
LocoTrack~\cite{cho24local} & Kub & 68.0 & 66.5 & 58.4 & 48.9 & 70.0 & 80.3 & 76.9 & 67.0 \\
BootsTAPIR~\cite{doersch24bootstap:} & Kub+ & 67.9 & 66.9 & 56.8 & 48.8 & 70.6 & 81.0 & 78.2 & 67.2 \\
CoTracker3-Kub~\cite{karaev25cotracker3} & Kub & 77.4 & 69.8 & 58.0 & 47.5 & 70.6 & 83.4 & 77.2 & 69.1 \\
CoTracker3~\cite{karaev25cotracker3} & Kub+ & 77.1 & 69.8 & 60.4 & 47.1 & 71.8 & 84.2 & 81.6 & 70.3 \\
\rowcolor[gray]{0.9}
\method & Kub & \textbf{81.7} & \textbf{73.8} & \textbf{65.9} & \textbf{59.3} & \textbf{74.4} & \textbf{94.5} & \textbf{84.4} & \textbf{76.3} \\
\bottomrule
\end{tabular}
\vspace{-0.5em}
\caption{\textbf{2D point tracking on the benchmarks of AllTracker}~\cite{harley25alltracker:}: \davgvis on DAVIS, DriveTrack, EgoPoints, Horse10, Kinetics, RGB-Stacking and RoboTAP\@.
Numbers for other methods are taken from AllTracker and CoWTracker~\cite{lai26cowtracker}.
Kub+: Kubric and additional training data; $^*$optical-flow models, applied zero-shot.
Best in bold.}%
\label{tab:supp:alltracker}
\vspace{-1em}
\end{table}

AllTracker~\cite{harley25alltracker:} evaluates point trackers on a wider set of benchmarks, which adds DriveTrack (driving), EgoPoints (egocentric videos) and Horse10 (animals) to the datasets of \cref{tab:tapvid}.
We run \method on these benchmarks with the same evaluation code, splits and metric (\davgvis) as AllTracker.
\Cref{tab:supp:alltracker} shows that \method is the most accurate method on each of the seven datasets, and that its average \davgvis of 76.3 exceeds that of CoWTracker~\cite{lai26cowtracker} by 2.7 and that of AllTracker by 5.0.

\section{Relation to dense tracking}%
\label{sec:vs-dense}

\method keeps the warp-and-refine update of CoWTracker~\cite{lai26cowtracker} and stays close to its architecture, which enables a direct comparison (\cref{tab:abl:head}), but changes what a token of the tracking head represents: a block of $8\times8$ pixels ($4\times4$ points of the stride-$\rho$ grid) in CoWTracker, and a single point here.
A dense head cannot incur one token per point; CoWTracker therefore decodes the outputs of its block tokens back to the grid with a DPT decoder and upsamples the tracks to full resolution with a learned convex upsampler, so that the points of a block share one token even where they move differently.
In \method, every track has its own token and is regressed at its own location, and the modules that process spatial maps become point-wise: the patch embedding becomes a linear map, the $3\times3$ convolutions of the decoder and of the readout become $1\times1$ convolutions, and the upsampler is removed.
The tracker is trained from scratch; the local context that single-point tokens lose comes from the support points around sparse queries, or from the other tracked points when these are dense (\cref{sec:supp-support}).

\section{Support points}%
\label{sec:supp-support}

\begin{table}[t]
\tablestyle{1.2pt}{1.05}
\begin{tabular}{lcccccccc}
\toprule
\multirow{2}{*}[-0.2em]{Support points}
& \multicolumn{2}{c}{DAVIS} & \multicolumn{2}{c}{RGB-S} & \multicolumn{2}{c}{RoboTAP} & \multicolumn{2}{c}{Mean} \\
\cmidrule(lr){2-3} \cmidrule(lr){4-5} \cmidrule(lr){6-7} \cmidrule(l){8-9}
& AJ\ua & \davgvis\ua & AJ\ua & \davgvis\ua & AJ\ua & \davgvis\ua & AJ\ua & \davgvis\ua \\
\midrule
\rowcolor[gray]{0.9}
Shared grid (ours) & \textbf{70.0} & 81.7 & 87.7 & \textbf{94.5} & \textbf{74.1} & \textbf{84.4} & \textbf{77.3} & \textbf{86.9} \\
Local ($15\times15$ lattice) & \textbf{70.0} & \textbf{82.0} & 87.2 & 94.1 & 73.9 & \textbf{84.4} & 77.0 & 86.8 \\
\begin{tabular}[c]{@{}l@{}}Local + global\\(CoTracker3)\end{tabular} & 69.3 & 81.4 & 86.3 & 93.6 & 73.8 & 84.2 & 76.5 & 86.4 \\
Global grid & 66.5 & 79.3 & \textbf{87.9} & 94.0 & 73.0 & 83.7 & 75.8 & 85.7 \\
\bottomrule
\end{tabular}
\vspace{-0.5em}
\caption{\textbf{Support points for sparse tracking}, added at inference: AJ and \davgvis on TAP-Vid DAVIS, RGB-Stacking and RoboTAP, sorted by mean AJ\@.
Best in bold; ours is shaded.}%
\label{tab:abl:support}
\vspace{-1em}
\end{table}

\Cref{tab:abl:support} compares ways of providing local context to sparse queries.
A $15\times15$ lattice around each query is as accurate as our grid but needs many more points per query, because our grid is slightly coarser and nearby queries share its nodes.
A global grid of 3{,}840 points per query frame is slightly less accurate, especially on DAVIS, because its points are spread over the whole image instead of being concentrated around the queries.
Our grid also outperforms the support of CoTracker3~\cite{karaev25cotracker3}, which combines a local lattice with a global grid.

\section{Computational cost}%
\label{sec:cost}

\begin{table}[t]
\tablestyle{2.0pt}{1.05}
\begin{tabular}{lcccccccc}
\toprule
& \multicolumn{4}{c}{CoWTracker} & \multicolumn{4}{c}{\method (1{,}000 queries)} \\
\cmidrule(lr){2-5} \cmidrule(l){6-9}
Frames & Backb. & Head & Total & Mem. & Backb. & Head & Total & Mem. \\
\midrule
24 & 277 & 237 & 525 & 10.3 & \textbf{229} & \textbf{79} & \textbf{308} & \textbf{6.6} \\
48 & 754 & 458 & 1209 & 16.9 & \textbf{638} & \textbf{145} & \textbf{782} & \textbf{8.5} \\
96 & 2353 & 881 & 3236 & 30.2 & \textbf{1959} & \textbf{276} & \textbf{2235} & \textbf{14.0} \\
125 & 3742 & 1133 & 4875 & 38.2 & \textbf{3080} & \textbf{351} & \textbf{3431} & \textbf{17.2} \\
\bottomrule
\end{tabular}
\vspace{-0.5em}
\caption{\textbf{Run time} (ms) and peak memory (GiB) of one forward pass on an H100 GPU, for CoWTracker and for \method with 1{,}000 queries tracked without support points.}%
\label{tab:supp:runtime}
\vspace{-1em}
\end{table}

The tracking head of \method requires $O(N^2T + NT^2)$ for $N$ tracked points and $T$ frames, regardless of the image size, whereas the dense head of CoWTracker always processes $HW/(4\rho)^2$ tokens per frame, one per $8\times8$ pixels.
The backbone is computed once per forward pass and shared by all points.

With sparse queries, the support points grow only with the area that the queries cover.
On TAP-Vid, \method reaches a higher AJ than CoWTracker in less time and with less memory, \eg 19 instead of 47\,GB on DAVIS (\cref{fig:speed}), where we time the complete evaluation of each video on an H100 GPU in bf16 with FlashAttention-3 and average the time over the videos.

When many points are tracked, they provide each other's context and need no support points.
\Cref{tab:supp:runtime} times one forward pass with 1{,}000 queries on an H100 GPU in bf16 with FlashAttention-3 and \texttt{torch.compile}, for the released CoWTracker at $336\times560$ pixels and \method at $384\times640$ pixels, \ie with the same $24\times40$ patch tokens per frame.
The head of \method, where the two methods differ, is 3.0--3.2 times faster than the dense head, and with a slightly faster backbone (1.18--1.21 times), a forward pass is 1.4--1.7 times faster and needs 45--64\% of the memory, \eg 3.4 instead of 4.9\,s and 17 instead of 38\,GiB for a 125-frame window.
When the motion of every pixel is required, a dense tracker, whose computational cost does not depend on the number of points, remains the natural choice, although \method is more accurate (\cref{tab:tapvid}), including when its tracks are used for bundle adjustment (\cref{tab:abl:ba}).

\section{Qualitative results}%
\label{sec:supp-qual}

\begin{figure*}[p]
\centering
\includegraphics[width=\linewidth]{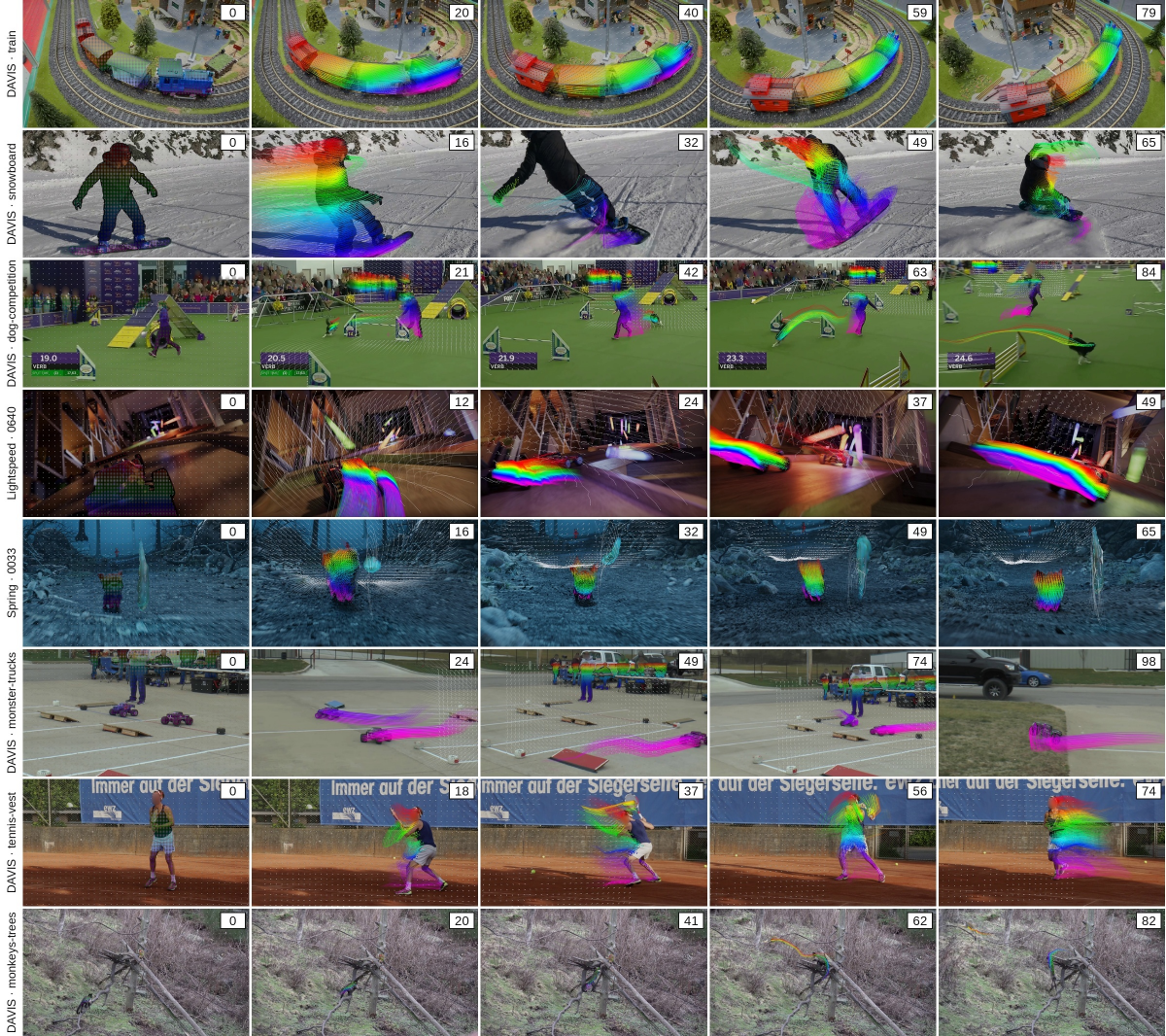}
\vspace{-1.5em}
\caption{\textbf{2D point tracking with \method.}
Each row follows the query points of the first frame through the video; points on the objects are coloured by query and white points sample the background.
These videos combine fast motion, strong deformation, small objects and occlusions, \eg the snowboarder and the tennis player, the small dog among the obstacles, the fast car in a dark scene (Lightspeed~\cite{rockwell25dynamic}) and the monkeys camouflaged in the branches.
The tracks of \method stay on the same object parts throughout.}%
\label{fig:supp:qual-tracks-a}
\end{figure*}

\begin{figure*}[p]
\centering
\includegraphics[width=\linewidth]{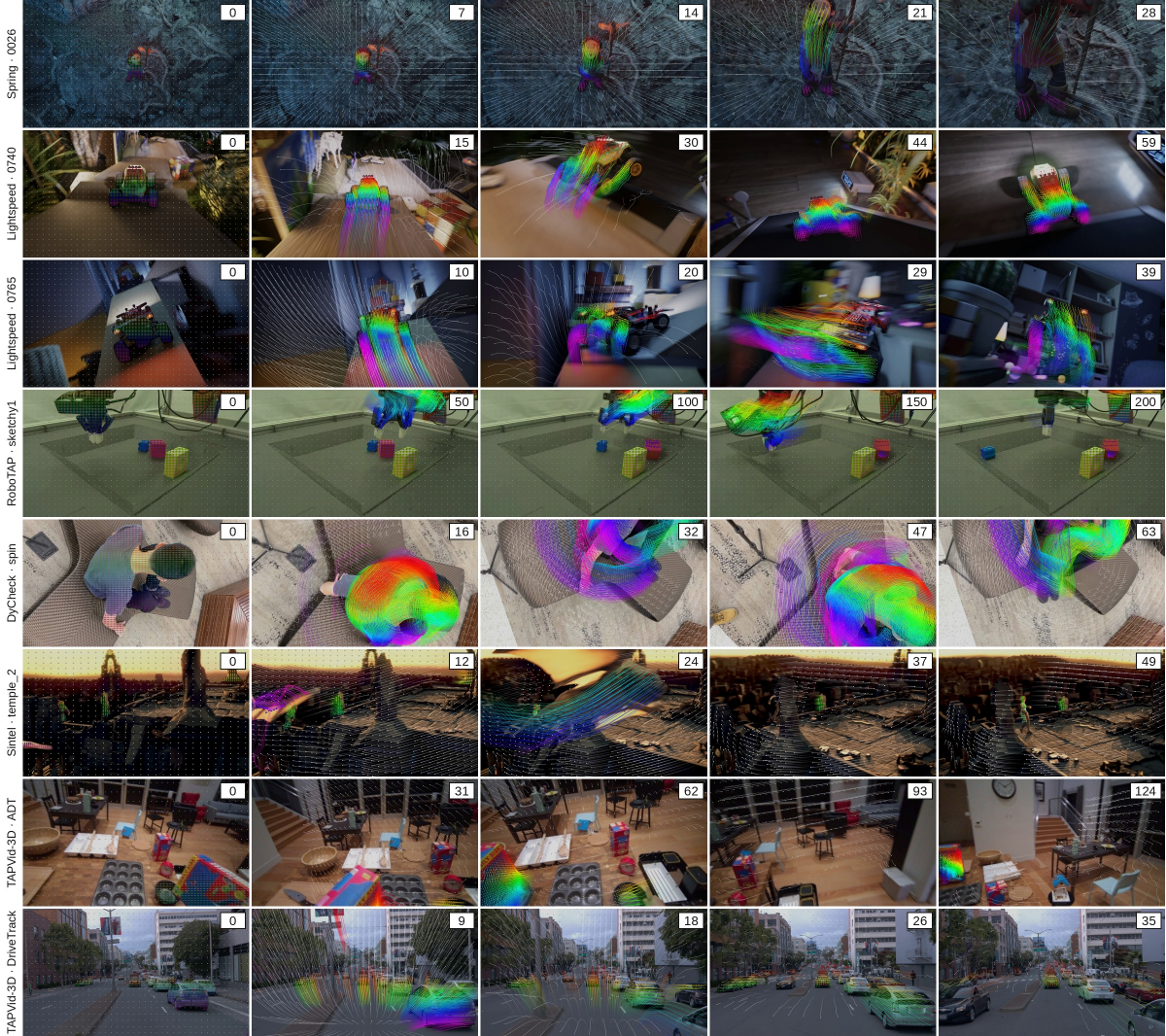}
\vspace{-1.5em}
\caption{\textbf{2D point tracking with \method} (continued) on synthetic scenes with fast camera motion and low light (Spring~\cite{mehl23spring:}, Lightspeed~\cite{rockwell25dynamic}, Sintel~\cite{butler12a-naturalistic}), a robot arm moving textureless blocks (RoboTAP~\cite{vecerik2024robotap}), a person turning around (DyCheck~\cite{gao22monocular}), an egocentric hand--object interaction (Aria Digital Twin~\cite{pan23aria}) and a street with many similar cars (DriveTrack~\cite{balasingam24drivetrack:}).}%
\label{fig:supp:qual-tracks-b}
\end{figure*}

\begin{figure*}[p]
\centering
\includegraphics[width=\linewidth]{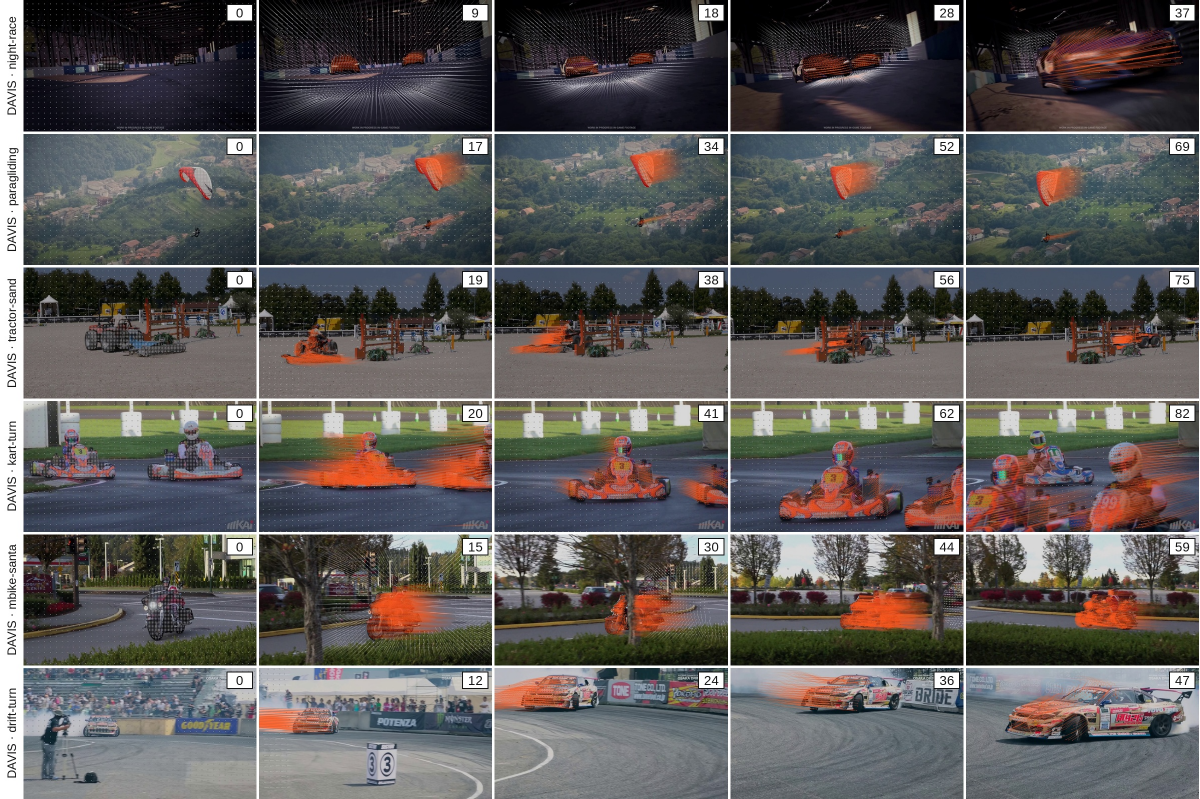}
\vspace{-1.5em}
\caption{\textbf{Motion state predicted by \method}: points are coloured from white (static) to orange (moving in 3D).
In most of these videos, the camera follows the moving object, so the background moves more in the image than the object, and image motion cannot tell them apart.
\method marks the cars, karts, riders and the paraglider as moving and the background as static.}%
\label{fig:supp:qual-motion-a}
\end{figure*}

\begin{figure*}[p]
\centering
\includegraphics[width=\linewidth]{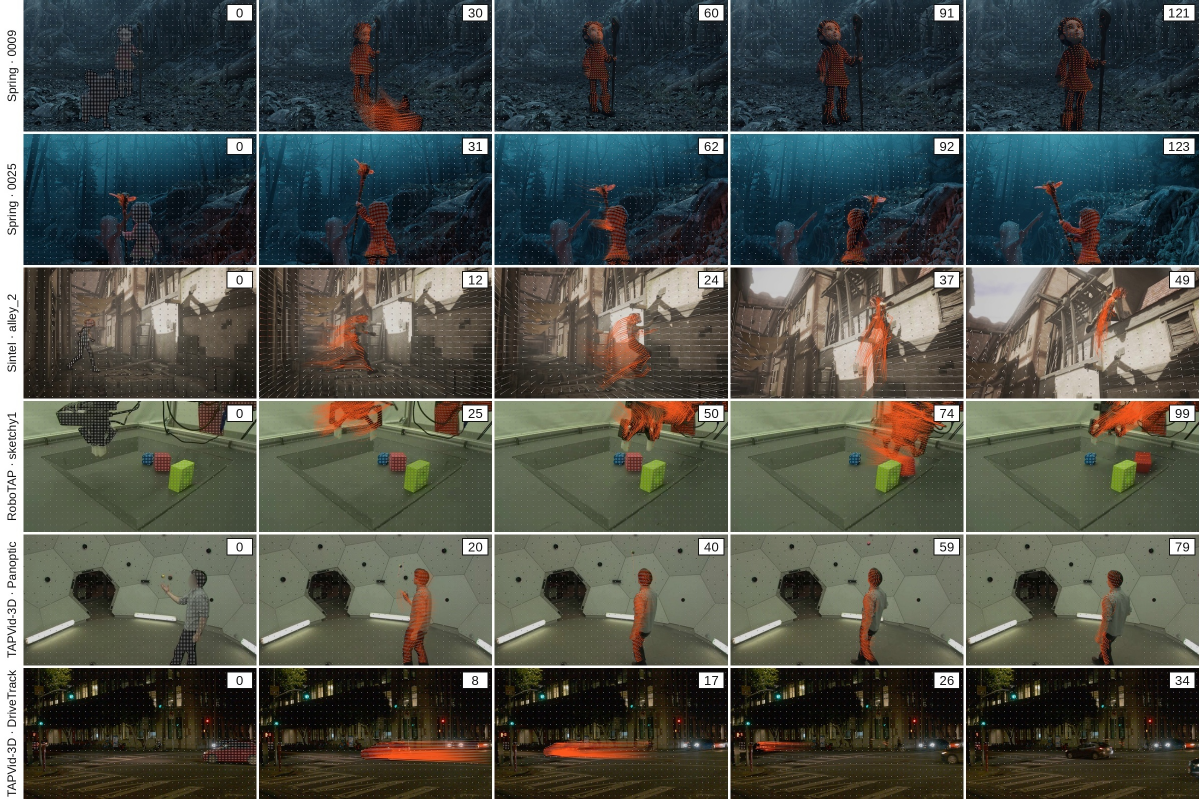}
\vspace{-1.5em}
\caption{\textbf{Motion state predicted by \method} (continued), white for static and orange for moving points, with a moving camera (Spring~\cite{mehl23spring:}, Sintel~\cite{butler12a-naturalistic}, DriveTrack~\cite{balasingam24drivetrack:}) and a static one (RoboTAP~\cite{vecerik2024robotap}, Panoptic Studio~\cite{joo15panoptic}).
On DriveTrack, the passing car is marked as moving while the parked cars and the street stay static.}%
\label{fig:supp:qual-motion-b}
\end{figure*}

\begin{figure*}[t]
\centering
\includegraphics[width=\linewidth]{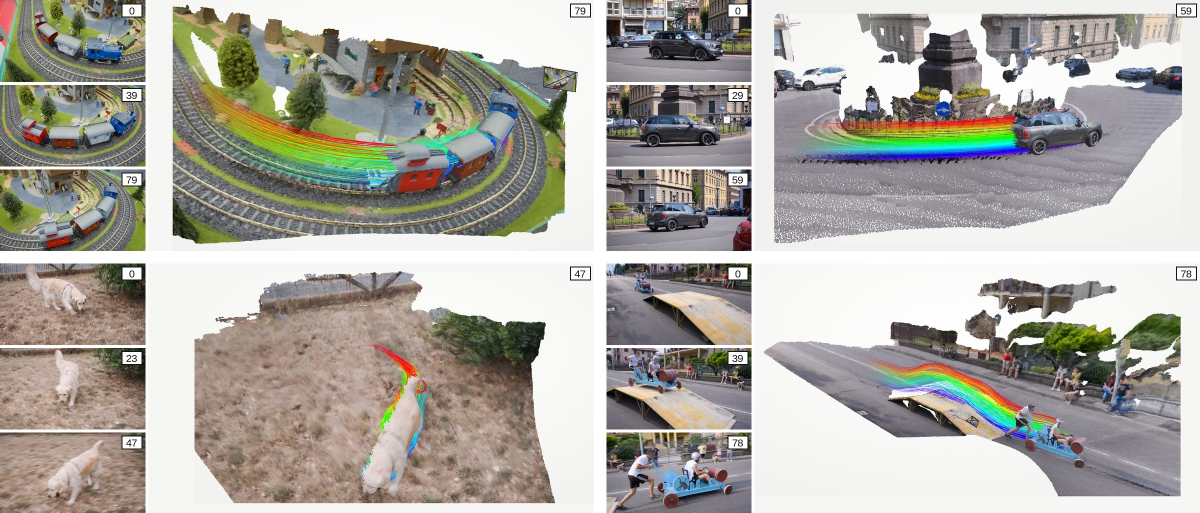}
\vspace{-1.5em}
\caption{\textbf{3D point tracking with \method.}
The 2D tracks of \method are lifted to 3D with the depth and cameras of VGGT-$\Omega$~\cite{wang26vggt-omega} and drawn up to the last of the input frames on the left.
The 3D trajectories follow the train along its curved track, the car around the roundabout, the dog through the grass and the cart over the ramp, separated from the static scene.}%
\label{fig:supp:qual-3d}
\end{figure*}

\begin{figure*}[p]
\centering
\includegraphics[width=\linewidth]{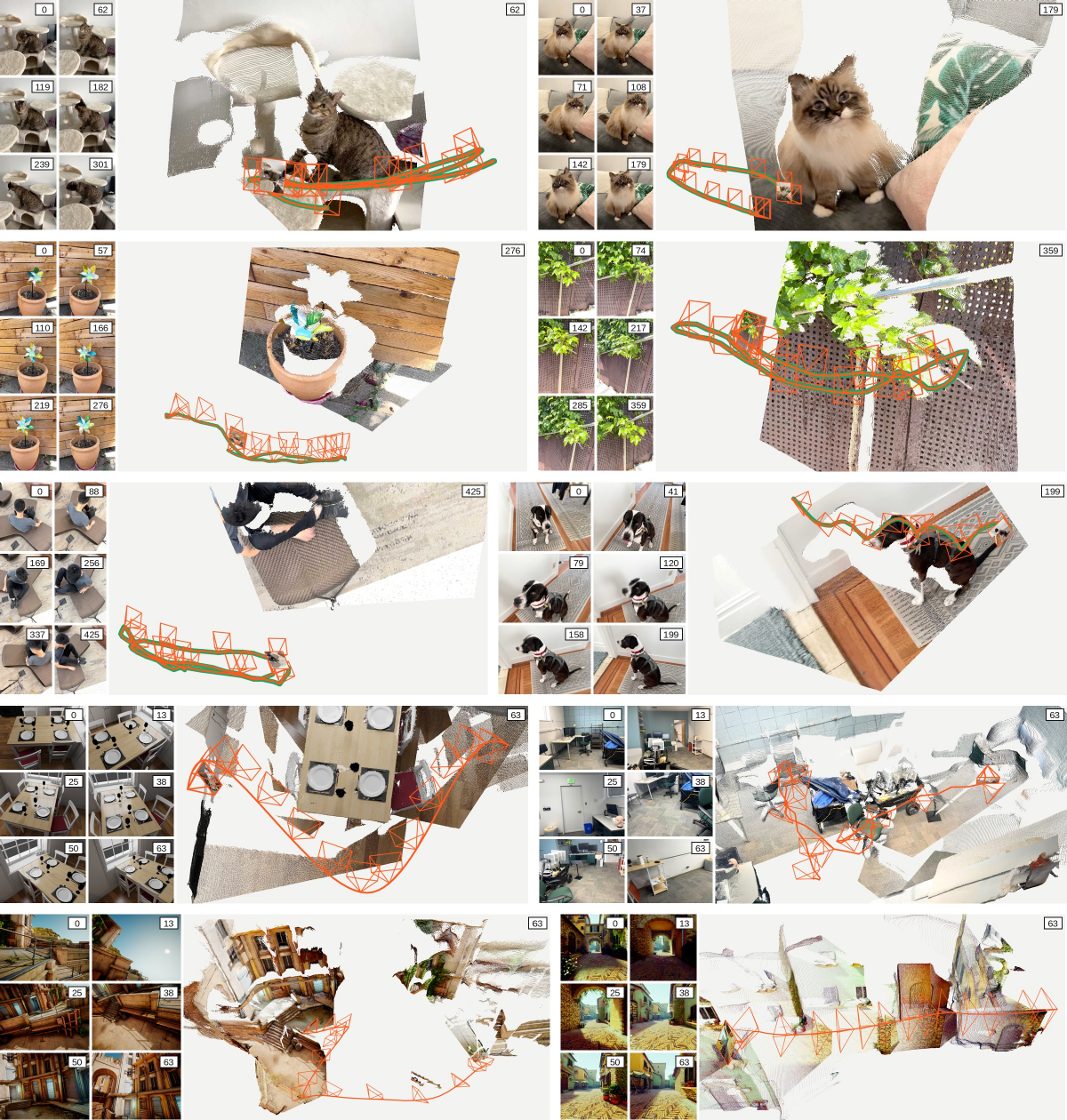}
\vspace{-1.5em}
\caption{\textbf{Camera estimation by bundle adjustment on the tracks of \method}, on dynamic videos of DyCheck~\cite{gao22monocular} (top three rows) and static scenes of Neural RGB-D~\cite{azinovic22neural}, ScanNet++~\cite{yeshwanth23scannet:}, TartanAir~\cite{wang20tartanair:} and TartanGround~\cite{patel25tartanground:} (bottom two rows).
Our cameras are orange and the ground truth is green (DyCheck); the point cloud is the depth of VGGT-$\Omega$~\cite{wang26vggt-omega} for one frame (DyCheck) or a few frames (static scenes), placed with our cameras.
In DyCheck, a hand-held phone moves around moving people, pets and objects; our trajectories follow the ground truth closely there and stay smooth along the long, curved paths of the static scenes.}%
\label{fig:supp:qual-camera}
\end{figure*}

We show further results of \method on videos with fast motion, strong deformation, low light, textureless surfaces and cameras that follow the moving objects: 2D point tracking (\cref{fig:supp:qual-tracks-a,fig:supp:qual-tracks-b}), the motion state (\cref{fig:supp:qual-motion-a,fig:supp:qual-motion-b}), 3D point tracking (\cref{fig:supp:qual-3d}) and camera estimation (\cref{fig:supp:qual-camera}).

\section{Limitations}%
\label{sec:limits}

\method is trained only on synthetic Kubric videos, whose objects are rigid, so it learns the motion state of deforming objects only indirectly; fine-tuning on real videos with pseudo-labels, as in CoTracker3~\cite{karaev25cotracker3}, could improve it.
In 3D, its accuracy is bounded by the depth used to lift its tracks: with ground-truth depth, its \apd roughly doubles (\cref{tab:tapvid3d}), so better depth estimators translate directly into better 3D tracks.
\method is designed for the few hundred or thousand tracks that most applications need; when the motion of every pixel is required, a dense tracker remains the natural choice.
Finally, for both \method and CoWTracker, most of the run time is spent in the backbone (\cref{tab:supp:runtime}), so reaching a similar accuracy with a smaller backbone is a promising direction.

\end{document}